%% file: main.tex
\documentclass[sigconf,10pt, nonacm]{acmart}

\setcopyright{none}
\renewcommand{\footnotetextcopyrightpermission}[1]{}

\usepackage{kotex}
\usepackage{xcolor}
\usepackage{xspace}
\usepackage{enumitem}
\usepackage{multirow}
\usepackage{threeparttable}
\usepackage{graphicx}
\usepackage{booktabs}
\usepackage{adjustbox}
\usepackage{float}

\newenvironment{sitemize}{%
  \begin{list}{$\bullet$}{%
    \setlength{\leftmargin}{1em}}%
  }{\end{list}}
\newenvironment{s-equation}{%
  \begin{equation} \small%
  }{\end{equation}}
  
\newcommand{\subtopic}[1]{\vspace{1mm} \noindent\textbf{#1}}
\newcommand{\subtopicit}[1]{\vspace{1mm} \noindent\textit{#1}}

\newcommand{\secref}[1]{Section~\ref{#1}}

\newcommand{\sys}{\textsf{\small{BlinkAgent}}\xspace}

\newcommand{\vDec}{\textsf{\small Decoding}\xspace}
\newcommand{\vDecFL}{\textsf{\small Decoding+FL}\xspace}
\newcommand{\vDir}{\textsf{\small Direct}\xspace}
\newcommand{\vDirFL}{\textsf{\small Direct+FL}\xspace}

\newcommand{\full}{\textsf{\small Full}\xspace}
\newcommand{\aggressive}{\textsf{\small Aggressive}\xspace}
\newcommand{\aqua}{\textsf{\small AQuaUI}\xspace}
\newcommand{\fl}{\textsf{\small FL}\xspace}
\newcommand{\notree}{\textsf{\small FL-w/o-tree}\xspace}
\newcommand{\post}{\textsf{\small Post-FL}\xspace}

\begin{document}
 
\title{BlinkAgent: Rethinking On-Device VLM Inference for Low-Latency Mobile GUI Agents}

\author{Chihun Choi$^{\dagger}$, Jungyoon Shin$^{\dagger}$, Hyosu Kim$^{\ddagger}$, Sunjae Lee${\textsuperscript{\S}}$, Sangeun Oh$^{\dagger}$}
\affiliation{
    \institution{$^{\dagger}$Korea University, S. Korea \quad$^{\ddagger}$Chung-Ang University, S. Korea \quad${\textsuperscript{\S}}$Sungkyunkwan University, S. Korea}
    \country{}
}
\email{sangeunoh@korea.ac.kr}

\input{00_Abstract}

\maketitle

\input{01_Introduction}

\input{02_Motivation}
\input{03_System_Design}

\input{04_Implementation}
\input{05_Evaluation}
\input{06_Discussion}

\input{07_Related_Work}

\input{08_Conclusion}


\bibliographystyle{ACM-Reference-Format}
\bibliography{references}

\appendix
\raggedbottom  
\input{09_Appendix}

\end{document}

%% file: 00_Abstract.tex
\begin{abstract}

On-device mobile GUI agents promise to operate smartphone apps for users without the privacy, cost, and availability concerns of cloud-hosted models. Yet today's agents, built on small vision-language models (VLMs), remain slow: with NPU acceleration on a flagship smartphone, we measure 26.1--32.5 seconds for two-step tasks and up to 95.2 seconds for more complex ones, at least 79.6\% of which is model inference. The bottleneck lies in the VLM inference pipeline: at every step, prefill processes over a thousand visual tokens and decoding runs the language model tens to hundreds of times. We present \sys, a fully on-device agent that restructures the pipeline to cut inference latency without accuracy loss. \sys first applies UI-aware token reduction: it groups visual tokens by UI element using the accessibility tree and keeps only a few representatives per group. It then predicts actions directly from a single prefill pass while decoding only when text is needed. To sustain these savings across steps, it carries each past step as a few dozen learned tokens rather than a screenshot. On a Galaxy S26 Ultra, averaged across three benchmarks, \sys takes 2.05 seconds of inference per step, 2.2$\times$ faster than the fastest baseline, and improves the task success rate by 10.7 percentage points over the most accurate baseline; it also completes ten everyday tasks up to 3.46$\times$ faster.

\end{abstract}

%% file: 01_Introduction.tex
\section{Introduction}

Mobile GUI agents---systems that operate smartphone apps for users by perceiving the screen and issuing a touch or keyboard action at each step---have attracted significant attention~\cite{ChSh25, ShWa25}. Because they interact through the same graphical user interface (GUI) as humans, they can automate multi-step tasks in diverse apps without app-specific APIs, offering convenience in everyday use and accessibility for users with motor or visual impairments~\cite{vu2023voicify, ansah2026insight}. Rapid progress in vision-language models (VLMs) has made this increasingly feasible, and major smartphone vendors have begun integrating agentic capabilities into their platforms~\cite{google2026androidagents, samsung2026agenticai, honor2024magic7, apple2026siriai}.

However, many existing mobile GUI agents rely on large foundation models hosted in the cloud~\cite{ChZh25, JuWa24, wen2024autodroid, lee2024mobilegpt, ICLR2025_01a83bc2, tian2026agentprog}, uploading the user's screen content to a remote server at every step. This reliance exposes sensitive on-screen information, such as private messages and authentication codes, to a third party, incurs API fees that grow with every step, and leaves the agent unusable without reliable connectivity. These privacy, cost, and availability concerns motivate running the agent entirely on the device.

A mainstream approach to on-device agents is to specialize an existing small VLM for GUI grounding and navigation~\cite{ZhLi26, YuQi25, luo2025gui, YuLi25}. These efforts typically train models with 4B parameters or fewer on GUI interaction data, through supervised fine-tuning or reinforcement learning, to interpret screens and select actions. Quantization then lets such models fit within smartphone memory. However, inference can still dominate task execution. In our measurements on a Samsung Galaxy S26 Ultra with NPU acceleration, even models with only 2--3B parameters---UI-TARS-2B~\cite{YuQi25}, ScaleCUA-3B~\cite{ZhLi26}, and InfiGUI-R1-3B~\cite{YuLi25}---take 26.1--32.5 seconds to complete two-step tasks and up to 95.2 seconds for more complex ones. Across these models, inference accounts for at least 79.6\% of total task time, highlighting the need to address inference cost beyond model size alone.

\begin{figure}[t]               
  \centering
  \includegraphics[width=0.97\linewidth]{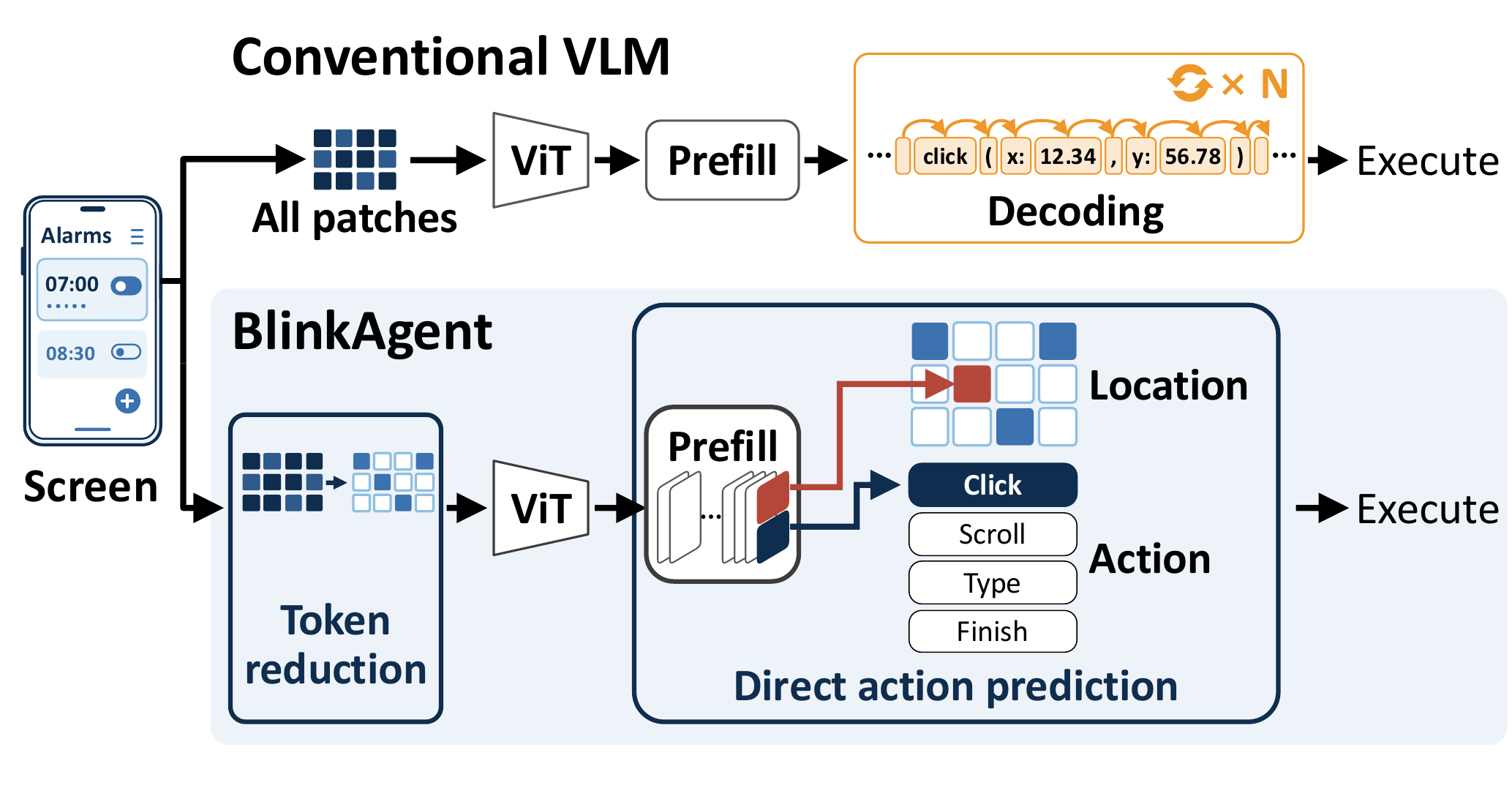}
  \vspace{-1.5em}
  \caption{Conventional VLM pipeline vs.\ \sys.}
  \label{fig:overview}
  \vspace{-1.6em}
\end{figure}

To pinpoint these costs, we analyze the VLM inference pipeline of on-device agents (Figure~\ref{fig:overview}, top). At each step, the model encodes the screenshot into visual tokens, processes them with the text prompt in a single forward pass through all language-model layers (\textit{prefill}), and generates the action as text, one token at a time (\textit{decoding}). Here, we identify two major bottlenecks. First, prefill must process many visual tokens. Agents feed the model the current screenshot and, to track earlier steps, often several past ones; in our measurements at a typical 1080$\times$2400 resolution, these contribute 5,646 visual tokens per step on average, 88.5\% of the input. Agents therefore often use a lower resolution~\cite{lin2025showui}, such as 540$\times$1200, yet about 1,375 visual tokens remain, still 65.2\% of the input. Second, decoding requires a separate forward pass for every output token. Agents that output only the action (e.g., a click with its coordinates) generate a median of 35 tokens per step, and those that output it together with their reasoning generate 98, so a single action can require tens to hundreds of sequential passes.

To address these problems, we present \sys, a fully on-device mobile GUI agent that lowers per-step latency on smartphones without sacrificing task accuracy. As illustrated in Figure~\ref{fig:overview}, the key idea of \sys is to restructure the VLM inference pipeline itself: it adds a \textit{token reduction} stage before prefill and removes the \textit{decoding} stage from its common execution path. This design rests on two intuitions about mobile GUI tasks. First, not every visual token needs to be prefilled: much of a GUI screen, such as backgrounds and the interiors of UI elements, is visually redundant. The \textit{token reduction} stage therefore removes such tokens before prefill, cutting its cost. Second, action selection does not inherently require text generation. A GUI action is a small, structured output---an action type and a target location---that can be encoded in one or two embeddings rather than spelled out as text tokens. \sys therefore predicts actions non-autoregressively, which we call \textit{direct action prediction}: it infers the action in a single prefill pass.

Realizing this design raises three challenges:
\textit{C1)~Which visual tokens to keep?} Information on a GUI screen is spatially uneven, so no uniform reduction fits the whole screen. \sys therefore reduces tokens adaptively: it uses the accessibility tree to group nearby tokens of the same UI element or of the background and keeps a few representatives per group, covering uniform regions with few tokens while preserving small icons and text.
\textit{C2)~How to predict an action in a single pass while supporting text arguments?} Direct action prediction must output an action without decoding, yet some actions, such as typing, still need an open-ended text argument. A standard VLM outputs only through its next-token head, so it can neither emit an action without spelling it out as text nor reserve text generation for the actions that need it. \sys instead predicts the action type and target location with dedicated heads from two learnable tokens in a single prefill pass, and generates text with an activated LoRA (aLoRA) adapter~\cite{NEURIPS2025_4d0b6303} only when needed.
\textit{C3)~How to sustain these savings across steps?} Even when each step is made cheap, the history that multi-step navigation relies on~\cite{YuQi25} can erode them: retaining past screenshots adds visual tokens to prefill, and generating text summaries adds decoding. \sys therefore condenses each step's screen into a few dozen learnable history tokens, written in the same prefill that predicts the action and read by later steps.

We implement \sys on Qwen2.5-VL-3B~\cite{ShBa25} and deploy it on the NPU of a Samsung Galaxy S26 Ultra with 8-bit weights and 16-bit activations. We evaluate it on three public benchmarks---Mobile\-Agent\-Bench~\cite{wang2024mobileagentbench}, AndroidWorld~\cite{ICLR2025_01a83bc2}, and AndroidLab~\cite{xu2025androidlab}---against baselines deployed on the same phone. On average, \sys takes 2.05\,s of inference per step, 2.2$\times$ faster than the fastest baseline, and improves the task success rate by 10.7 percentage points over the most accurate baseline. It also completes everyday tasks up to 3.46$\times$ faster. The latency gain follows from prefilling fewer tokens and skipping decoding in the common case. An ablation suggests that the accuracy gain comes mainly from direct action prediction rather than from the training data.

In summary, this paper makes the following contributions:
\begin{sitemize}
\vspace{-0.5em}
\item We characterize the latency of on-device GUI agents on a commodity smartphone and show that shrinking the model alone is insufficient: many visual tokens and autoregressive decoding remain major latency sources.
\item We present \sys, which restructures the VLM pipeline with UI-aware token reduction, direct action prediction with on-demand text decoding, and compact history.
\item We implement \sys on a Samsung Galaxy S26 Ultra and show on three public benchmarks that it is both faster and more accurate than on-device baselines.
\vspace{-0.5em}
\end{sitemize}

%% file: 02_Motivation.tex
\section{Background and Motivation}
\label{sec:motivation}

\subsection{VLM-Based GUI Agents}

A VLM-based GUI agent fulfills a user request through obser\-va\-tion--action steps. At each step, it captures the current screen and builds a prompt from the task instruction, a system description, and the interaction history. VLM inference then proceeds in three \textit{stages} (Figure~\ref{fig:overview}, top). First, \textit{vision encoding} converts the screenshot into visual tokens, which join the tokenized prompt. Second, \textit{prefill} processes the input tokens in parallel using a single \textit{forward pass} through all language-model layers, building the KV cache and producing the first output token. Third, \textit{decoding} reuses this cache to generate the remaining tokens autoregressively, one forward pass per token, until an end-of-sequence token is emitted. The agent parses the text into an action, executes it, and waits for the GUI to update (e.g., 2 seconds~\cite{ICLR2025_01a83bc2}) before the next step, until the task completes. On recent smartphones, the NPU increasingly accelerates VLM inference~\cite{lu2025bluelm, lu2025genieblue}.

\subsection{On-Device Latency Analysis} \label{sec:analysis}

\subtopic{End-to-End Task Latency.}
We deploy three GUI-specialized VLMs---UI-TARS-2B, ScaleCUA-3B, and InfiGUI-R1-3B---with reasoning enabled, on a Samsung Galaxy S26 Ultra using 8-bit quantization and screenshots downscaled to 540$\times$1200 (details in \secref{sec:eval}). Each agent performs ten everyday tasks from Mobile\-Agent\-Bench (MAB)~\cite{wang2024mobileagentbench} that all agents complete (Appendix~\ref{app:tasks}), so latency covers complete executions. By MAB's difficulty labels, five are easy (2 steps) and five medium or hard (3--9 steps). We run each task three times on the NPU and report the mean.

\begin{figure}[t]               
    \centering
    \includegraphics[width=0.97\linewidth]{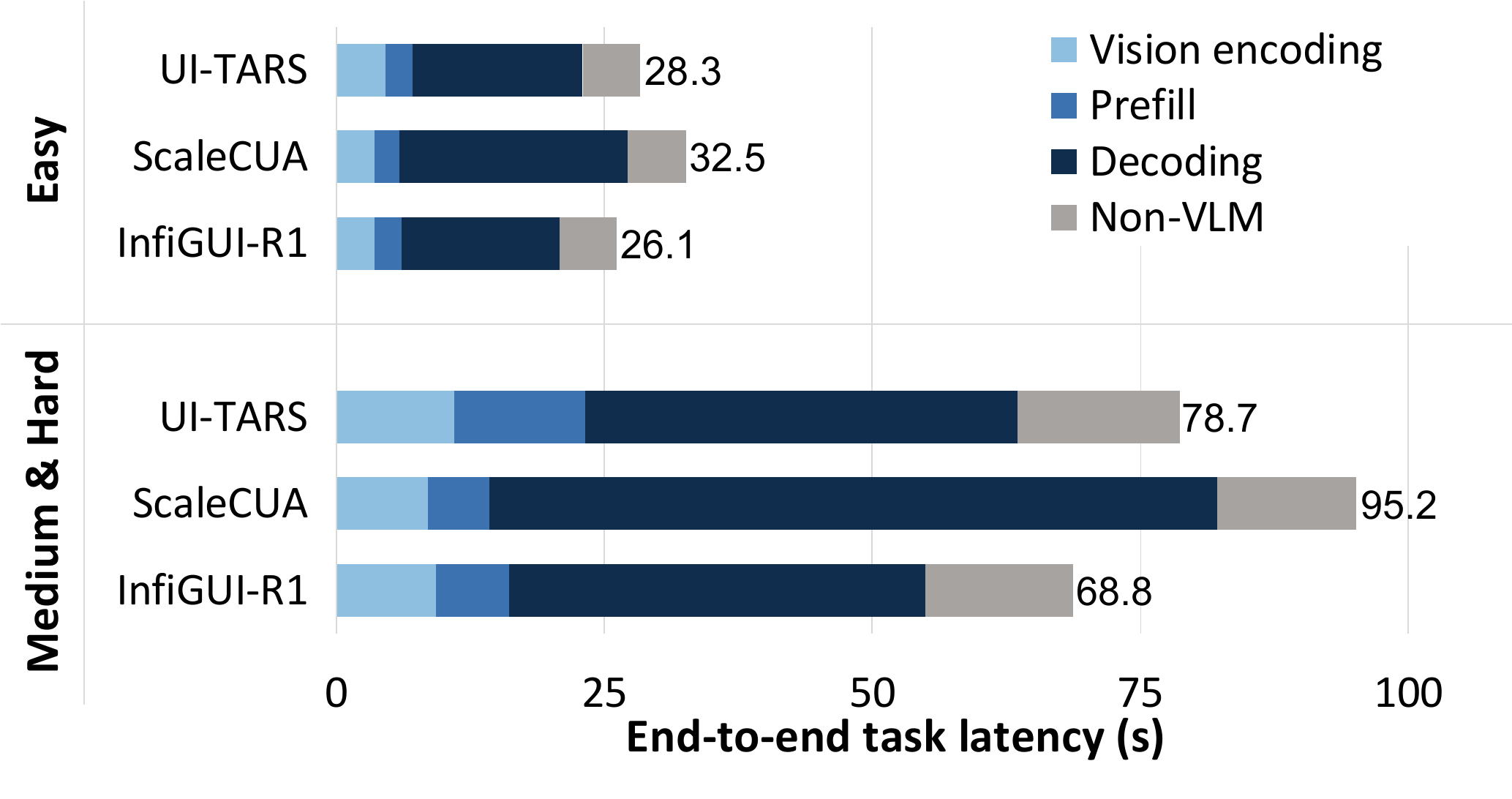}
    \vspace{-1.5em}
    \caption{End-to-end task latency of existing agents.}
    \vspace{-1.0em}
    \label{fig:moti_e2elatency}
\end{figure}

Figure~\ref{fig:moti_e2elatency} breaks down average end-to-end latency by task difficulty; the non-VLM time covers screen capture, prompt construction, action execution, and the 2-second wait after each action. Even with NPU acceleration, two-step easy tasks take 26.1--32.5\,s, and medium or hard tasks up to 95.2\,s. We make two observations. First, model compression and NPU acceleration alone are insufficient for practical latency: in every model, inference accounts for at least 79.6\% of task time in both groups, far exceeding the non-VLM time. Second, all three models show similar breakdowns despite differences in size and training, with decoding taking the largest share: on medium or hard tasks, vision encoding, prefill, and decoding average 12.1\%, 10.5\%, and 59.7\% of task time, with similar shares on easy tasks. We therefore examine prefill and decoding next, the two stages run by the language model. Vision-encoder optimization is outside our scope: for a given encoder, its cost depends primarily on the screenshot resolution, and reducing it calls for orthogonal techniques such as more efficient encoders~\cite{vasu2025fastvlm, bolya2023token}, which we discuss in \secref{sec:discussion}.

\begin{figure}[t]               
    \centering
    \includegraphics[width=0.97\linewidth]{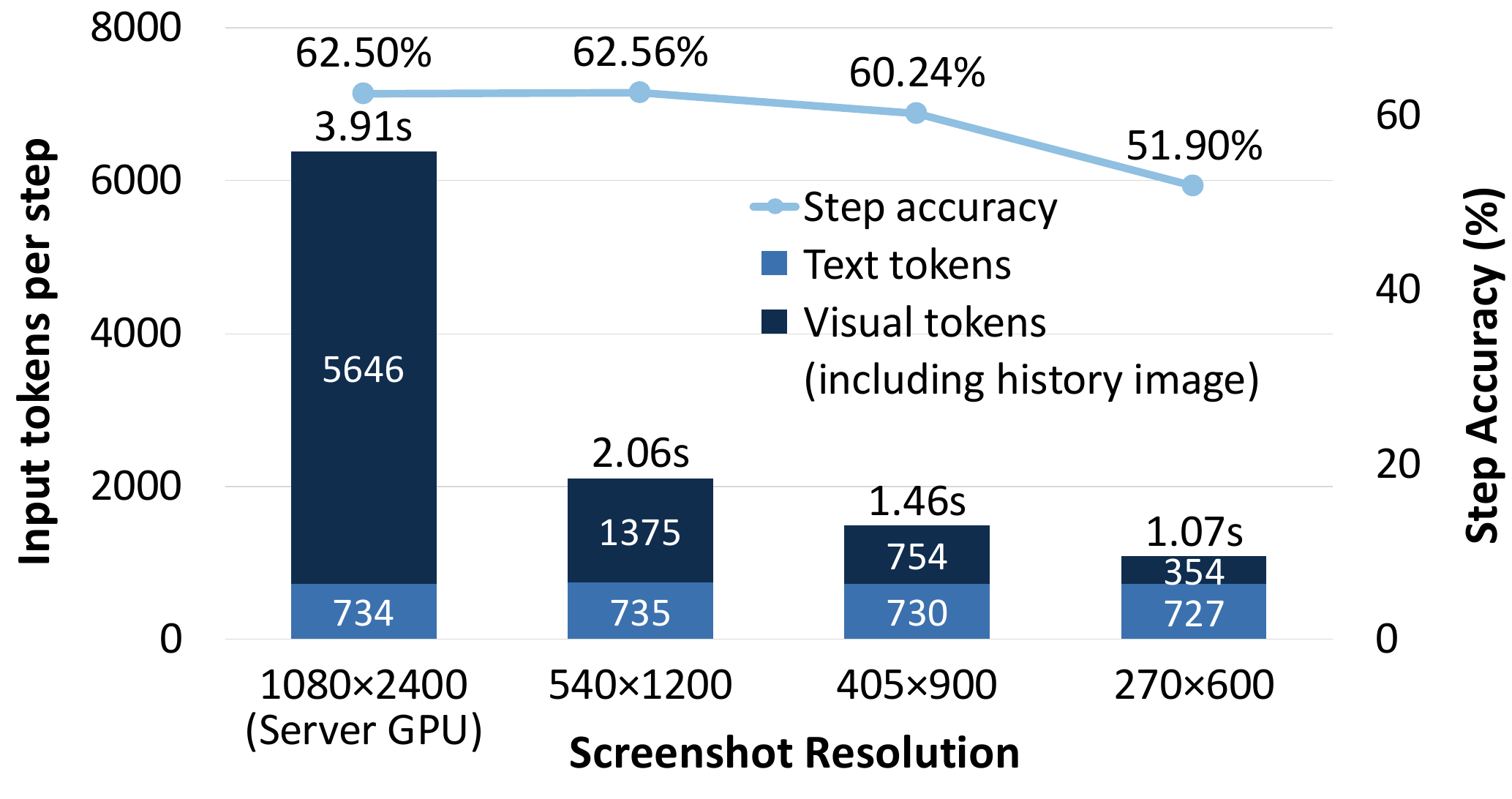}
    \vspace{-1.5em}
    \caption{Effect of screenshot resolution. Numbers above the bars are per-step prefill latency.}
    \vspace{-1.5em}
    \label{fig:moti_prefill}
\end{figure}

\subtopic{Prefill Cost Analysis.} 
Prefill latency grows with the number of input tokens, most of which are visual tokens from screenshots. Figure~\ref{fig:moti_prefill} shows the input token composition, per-step prefill latency, and step accuracy at different screenshot resolutions, averaged over the same three models. We measure them on 560 steps from AndroidControl~\cite{li2024effects}, an offline dataset whose per-step ground-truth actions let us compare resolutions on identical inputs. Step accuracy is the fraction of steps whose predicted action matches the ground truth under the benchmark's standard criteria. The visual-token counts cover the current screenshot and any past screenshots in the prompt, all resized to the given resolution. Past screenshots, which agents keep as history, account for 40.6\% of these tokens on average. At 1080$\times$2400, a typical screen resolution, all screenshots together contribute 5,646 visual tokens on average, 88.5\% of the input tokens.\footnote{The results at this resolution are from an RTX PRO 6000 GPU with the same quantization, for reference, as inference exceeds the phone's memory.} Downscaling to 540$\times$1200 reduces this count to about 1,375 while leaving step accuracy nearly unchanged; prefill then takes 2.06\,s per step. Below it, step accuracy declines, likely because small UI elements become hard to recognize, so 540$\times$1200 marks a practical limit for uniform downscaling in our experiments. Even there, however, visual tokens still account for 65.2\% of the input tokens, leaving substantial prefill overhead.

\begin{figure}[t]               
    \centering
    \includegraphics[width=0.97\linewidth]{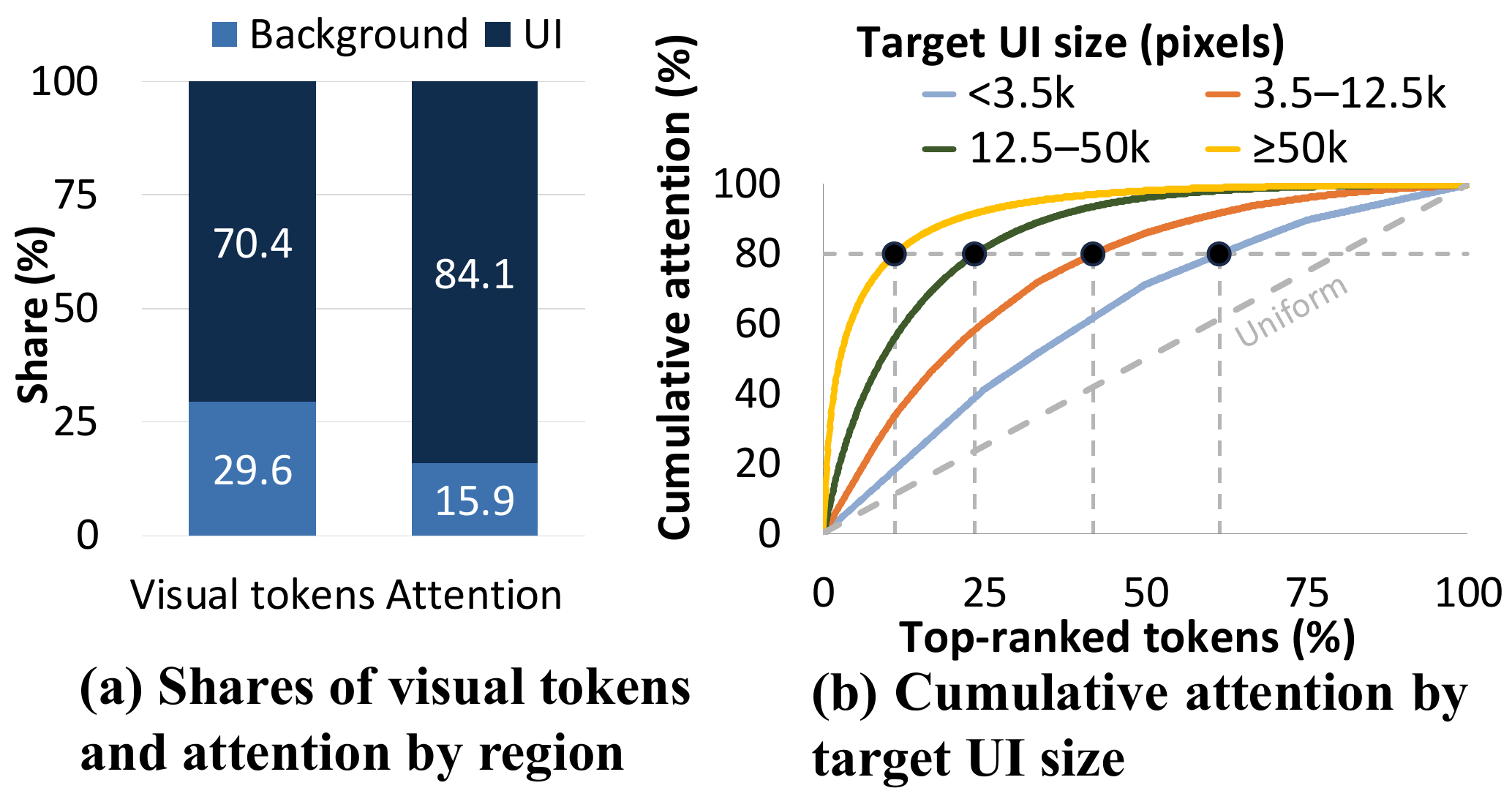}
    \vspace{-1.2em}
    \caption{Attention of ScaleCUA-3B over visual tokens.}
    \vspace{-1.5em}
    \label{fig:moti_attention}
\end{figure}

Cutting this overhead further requires reducing tokens non-uniformly, which is worthwhile only if some screen regions need fewer tokens than others. To examine this, we analyze where a model attends when selecting an action. We run ScaleCUA-3B on 3,778 click steps from AndroidControl at 540$\times$1200 and record how much attention each visual token of the current screenshot receives when the model generates the click coordinates, averaged over all heads of layer 28 (of 36).\footnote{To capture where the model looks, we select layer 28, whose attention aligns best with the ground-truth click location, following prior work~\cite{khayatkhoei2025mllms, kang2025your}.} We normalize these values to sum to one, so that each is the token's share of the attention paid to the screenshot. We label a visual token as \textit{UI} if it lies within a leaf or interactive (e.g., clickable) node of the accessibility tree recorded with the screenshot, and as \textit{background} otherwise. As Figure~\ref{fig:moti_attention}(a) shows, background tokens make up 29.6\% of the visual tokens but receive only 15.9\% of the attention, about half their share, suggesting that part of the background can be represented more sparsely.

Attention is uneven within UI elements as well. For each step, we take the \textit{target} element, the one containing the ground-truth click, and rank its visual tokens by the attention they receive. Figure~\ref{fig:moti_attention}(b) plots the cumulative share of a target's attention that its top $x$\% of tokens receive, averaged over targets of each size. If attention were spread evenly within an element, the curve would follow the diagonal marked \textit{Uniform}; the higher it rises above this line, the more the attention is concentrated on a few tokens. The curves rise higher as targets grow: for example, 80\% of the attention falls on the top 61.4\% of the tokens in the smallest targets (under 3,500 pixels in area), but on only the top 11.1\% in the largest (at least 50,000 pixels). Together, Figure~\ref{fig:moti_attention}(a) and (b) indicate that token demand varies across the screen: the background and large UI elements leave room for sparser representation, whereas small elements leave much less. Exploiting this requires knowing, at runtime, whether each token belongs to the background or to a particular UI element, which we address in \secref{sec:token_reduction}.

\begin{figure}[t]               
    \centering
    \includegraphics[width=0.97\linewidth]{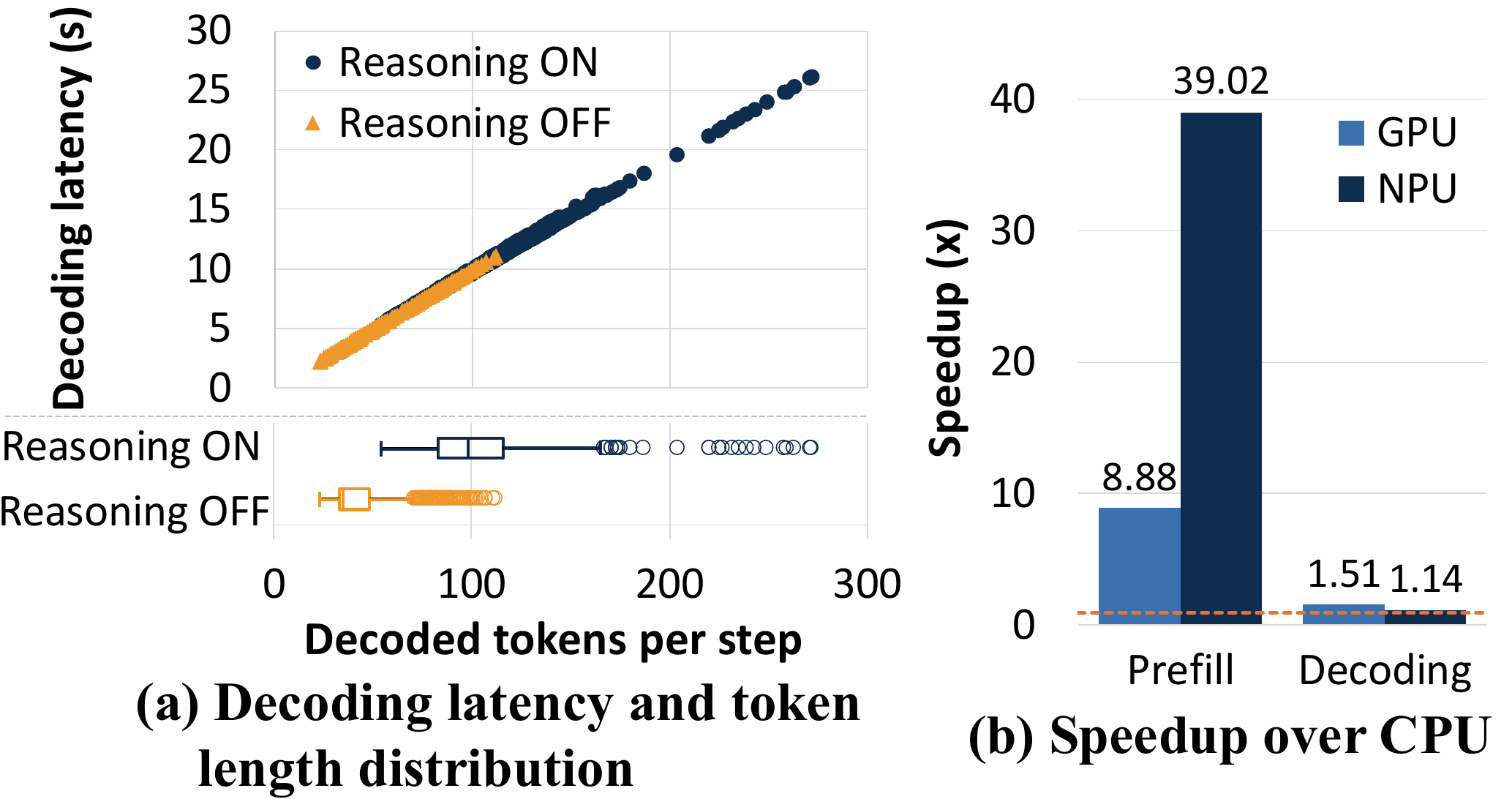}
    \vspace{-1.2em}
    \caption{Decoding cost analysis of six agents.}
    \vspace{-1.5em}
    \label{fig:moti_decoding}
\end{figure}

\subtopic{Decoding Cost Analysis.}
Decoding latency is the product of the number of output tokens and the latency per token, since each token requires its own pass. Figure~\ref{fig:moti_decoding}(a) plots decoding latency against output length for each step as six agents perform all 100 MAB tasks on the NPU, with the distribution of output lengths below. Three agents reason before acting and three emit only the action;\footnote{With reasoning: GUI-R1-3B, ScaleCUA-3B, and InfiGUI-R1-3B. Without reasoning: Qwen2.5-VL-3B, ScaleCUA-3B, and InfiGUI-R1-3B; the latter two are run both with and without reasoning.} we group the points accordingly, as agents within a group nearly overlap. Each token costs about 97.8\,ms, and the reasoning agents generate a median of 98 tokens per step, taking 9.50\,s. Dropping the reasoning shortens the output but does not remove the cost: writing out the action alone takes a median of 35 tokens, or 3.48\,s per step. This is still the largest share of the per-step inference time (57.0\%).

The other factor, per-token latency, remains high even on the NPU, because accelerators help decoding far less than prefill. Figure~\ref{fig:moti_decoding}(b) shows each stage's GPU and NPU speedup over the CPU, averaged over the six agents: prefill gains 8.88$\times$ and 39.02$\times$, but decoding only 1.51$\times$ and 1.14$\times$. This gap is consistent with prior analyses~\cite{xu2025fast, chen2025heterollm}: prefill processes many tokens in a single pass, which accelerators compute in parallel, whereas a decoding pass processes only one, offering far less to parallelize. In summary, dropping reasoning still leaves tens of passes, and hardware cannot make each pass much faster; \sys therefore selects actions without decoding (\secref{sec:action_prediction}).

%% file: 03_System_Design.tex
\section{System Design of \textsf{BlinkAgent}}
\label{sec:design}

\input{03-1_Design_Overview}

\input{03-2_Token_Reduction}

\input{03-3_Action_Prediction}

\input{03-4_History_Embedding}

%% file: 03-1_Design_Overview.tex
\subsection{Design Overview}

\begin{figure}[t]               
    \centering
    \includegraphics[width=0.97\linewidth]{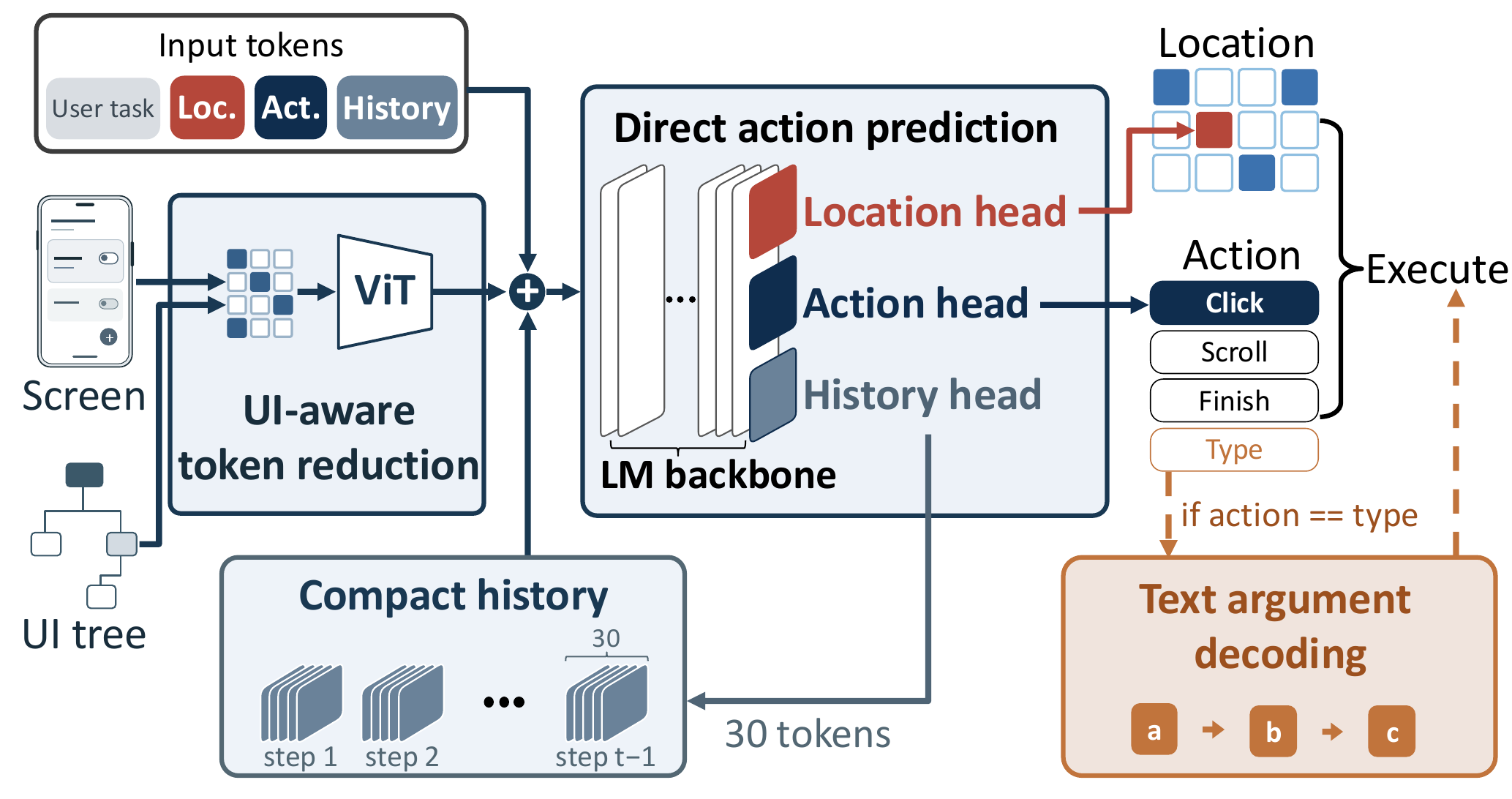}
    \vspace{-1.0em}
    \caption{Design overview of \sys.}
    \vspace{-1.5em}
    \label{fig:design_overview}
\end{figure}

Building on the latency analysis in \secref{sec:motivation}, we present \sys, a fully on-device mobile GUI agent designed to reduce per-step inference latency without accuracy loss. As shown in Figure~\ref{fig:design_overview}, its key idea is to restructure the VLM inference pipeline itself, rather than to shrink the model further. Before vision encoding, \sys selects which parts of the screenshot to keep as visual tokens, so that fewer tokens enter prefill. It then predicts the next action in a single prefill pass, bypassing autoregressive decoding on the common path. Realizing this design raises three challenges.

\subtopicit{\textbf{C1.} Which visual tokens to keep?}
\secref{sec:analysis} suggests that the background and large UI elements can spare tokens, but choosing them requires knowing which UI element, if any, each token belongs to, and pixel values alone do not reliably indicate this. \sys therefore uses the accessibility tree, which the platform provides at low cost, to group nearby visual tokens of the same UI element or the background. Within each group, it solves a facility-location problem~\cite{owen1998strategic} to select the tokens that best represent the rest, without training. This keeps every group represented and lets a few tokens cover uniform regions, such as backgrounds and button interiors, while preserving distinct details such as small icons and text (\secref{sec:token_reduction}).

\subtopicit{\textbf{C2.} How to predict an action in a single pass while supporting text arguments?}
\sys must predict an action in a single prefill pass, yet some actions, such as typing, still need an open-ended text argument. A standard VLM outputs only through its next-token head, so it can neither emit an action without spelling it out as text nor reserve text generation for the actions that need it. \sys instead appends two learnable tokens to the input, and a \textit{location head} and an \textit{action head} map their hidden states to the target location and action type. When the predicted action takes a text argument, \sys generates it with an aLoRA adapter~\cite{NEURIPS2025_4d0b6303}, which reuses the KV cache from that prefill (\secref{sec:action_prediction}).

\subtopicit{\textbf{C3.} How to sustain these savings across steps?}
\sys must sustain its savings in prefill tokens and decoding passes at every step, but the history that later steps rely on can erode them. Retaining past screenshots adds visual tokens to every prefill, while generating a text summary after each step adds decoding to the common path. \sys therefore appends a few dozen learnable history tokens to the input, and a \textit{history head} condenses each step's screen into them in the same prefill that predicts the action, for later steps to read. This keeps history compact, without past screenshots or additional decoding (\secref{sec:compact_history}).

%% file: 03-2_Token_Reduction.tex
\subsection{UI-Aware Token Reduction}
\label{sec:token_reduction}

Effective visual token reduction must remove redundancy while preserving the UI elements and visual context needed for action selection. Existing GUI-specific methods decide what to remove from pixel-level cues, such as color similarity and edge density~\cite{lin2025showui, xu2026spatio, li2026aquaui}. These cues, however, do not reliably indicate whether tokens belong to the same UI element. A single token can then represent distinct elements, such as a control and its same-colored surrounding panel, obscuring their boundary. Conversely, an element with edges or text appears visually complex, so even its nearly identical tokens can be retained. \sys instead uses the accessibility tree to determine which UI element each token belongs to, and selects representatives from nearby tokens of the same element. This keeps a token from representing another element while covering similar regions within each element with a few tokens. The selection also requires no training, as it relies only on the accessibility tree and pixel values.

\begin{figure}[t]               
    \centering
    \includegraphics[width=0.97\linewidth]{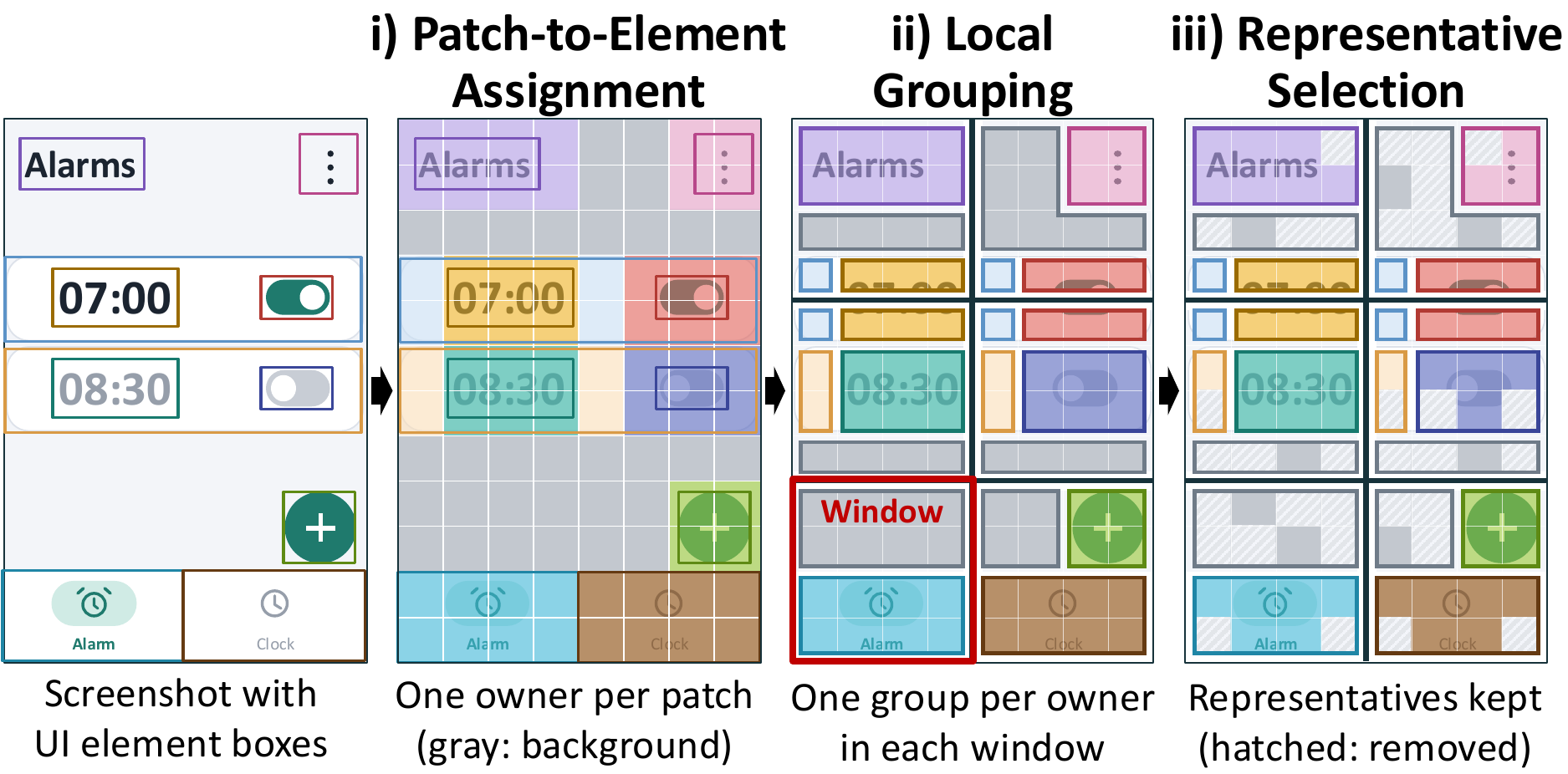}
    \vspace{-1.0em}
    \caption{UI-aware token reduction procedure.}
    \vspace{-1.5em}
    \label{fig:token_reduction}
\end{figure}

\sys selects patches from the screenshot before vision encoding. For our Qwen2.5-VL-3B backbone, each visual token corresponds to a 28$\times$28-pixel \textit{patch} of the preprocessed screenshot, so selecting patches determines which visual tokens are retained after encoding and passed to the language model. Figure~\ref{fig:token_reduction} outlines the procedure, in three parts.

\subtopic{i) Patch-to-Element Assignment.}
\sys first determines which UI element each patch belongs to. UI elements are the leaf nodes of the accessibility tree and their interactive ancestors, such as clickable or editable ones; layout-only containers are excluded. Since elements are often nested or adjacent, a patch may overlap several. \sys therefore computes, for each patch $i$ and element $u$, the fraction of the element that the patch covers, and assigns the patch to the element with the highest fraction, its \textit{owner}:
\begin{equation}
\scalebox{0.92}{$\displaystyle
\mathrm{frac}(i,u) = \frac{\mathrm{area}(P_i \cap B_u)}{\mathrm{area}(B_u)}, \quad
\mathrm{owner}(i) = \arg\max_{u \in \mathcal{U}} \mathrm{frac}(i,u),
$}
\end{equation}
where $\mathcal{U}$ is the set of UI elements, $P_i$ the screen region of patch $i$, $B_u$ the bounding box of element $u$, and $\mathrm{area}(\cdot)$ the area of a region in pixels. Normalizing by element area favors elements more fully covered by the patch, helping preserve small elements nested within larger ones. Ties among overlapping elements are broken arbitrarily, and patches that overlap no element are assigned to the background.

\begin{figure*}[t]
    \centering
\includegraphics[width=0.97\linewidth]{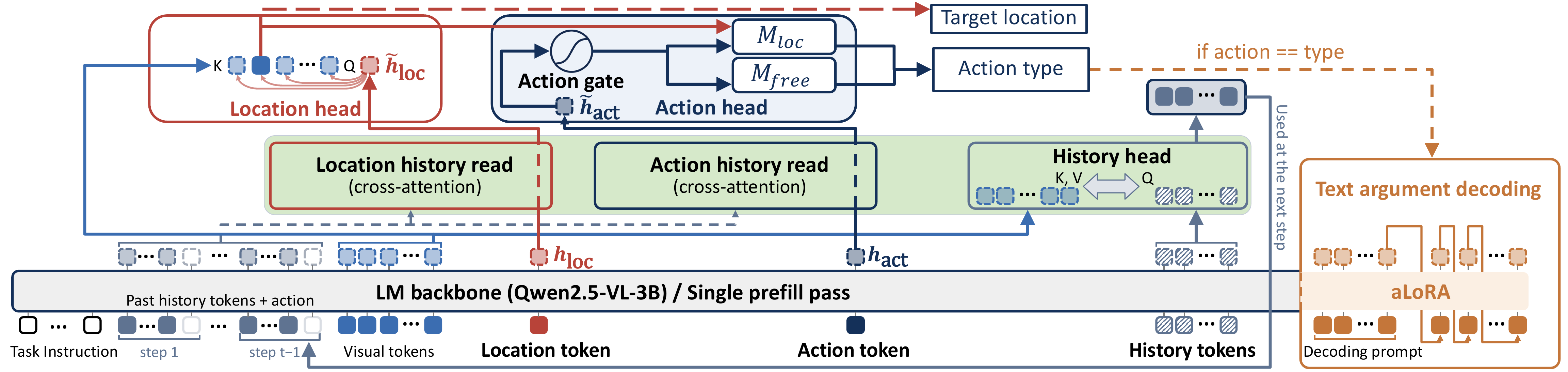}
    \vspace{-0.5em}
    \caption{Model architecture of \sys. The history components (green) are described in \secref{sec:compact_history}.}
    \vspace{-1.0em}
    \label{fig:model}
\end{figure*}

\subtopic{ii) Local Grouping.}
\sys then forms the groups from which representatives are selected. It divides the screenshot's patch grid into non-overlapping windows of 4$\times$4 patches and, within each window, groups the patches that share an owner, treating the background as one more owner. An element spanning several windows is thus split into one group per window, and a window covering several elements holds one group for each. Selecting representatives per group distributes them across an element's extent, each standing in only for nearby patches. The windows also bound each group to 16 patches, keeping selection inexpensive even when an element or the background spans hundreds.

\subtopic{iii) Representative Selection.}
Within each group $G$, \sys keeps the patches that best stand in for the others. It first measures how well patch $j$ can substitute for patch $i$ by their similarity in color and proximity on the patch grid:
\begin{equation}
\scalebox{0.92}{$\displaystyle
\mathrm{sim}(i,j) = \exp\left(-\frac{\mathrm{MSE}(x_i, x_j)}{\sigma^2} - \frac{\lVert c_i - c_j \rVert^2}{L^2}\right),
$}
\end{equation}
where $x_i$ is the vector of RGB pixel values in $P_i$, each in $[0, 255]$, $\mathrm{MSE}$ the mean squared error, and $c_i$ the coordinate of $P_i$ on the patch grid; $\sigma$ and $L$, empirically set to 2 and 4, control how quickly the similarity decays with color difference and grid distance. The similarity is thus high only for patches nearly identical in color and close on the grid.

For each group $G$, let $S_G \subseteq G$ denote the set of patches kept as its representatives. We formulate the choice of representatives $S_G$ as a facility-location problem~\cite{owen1998strategic} that maximizes
\begin{equation}
\scalebox{0.92}{$\displaystyle
F(S_G) = \sum_{i \in G} \max_{j \in S_G} \mathrm{sim}(i,j) - \lambda \lvert S_G \rvert,
$}
\end{equation}
where the maximum is zero when $S_G$ is empty, so that $F(\emptyset) = 0$. The first term rewards sets in which every patch has a close representative, and the second charges a cost $\lambda$, empirically set to 0.25, for each representative. \sys maximizes $F$ greedily: starting from an empty set, it repeatedly adds the patch $j \in G$ with the largest gain $F(S_G \cup \lbrace j \rbrace) - F(S_G)$ and stops when no gain is positive. The patches kept for the whole screenshot are the union of $S_G$ over all groups.

This selection adapts token reduction to each group's redundancy: patches that differ in color are each kept, whereas a uniform group is covered by a few. Every group also retains at least one representative, since $\mathrm{sim}(j,j) = 1$ gives the first selected patch a gain of at least $1 - \lambda > 0$. A group of $n$ patches thus retains at least $1/n$ of them. Small elements typically form small groups, so this lower bound is high (1/2 for a group of two), whereas large elements and the background can form groups of up to 16, which can be reduced further. This matches \secref{sec:analysis}, which suggested more room for sparser representation in the background and large elements than in small ones.

\subtopic{Applying the Selection.}
\sys applies the selection without changing the vision encoder's input shape, which must stay fixed on the NPU (\secref{sec:impl}). The vision encoder still receives the full screenshot, but \sys masks the unselected patches in its self-attention by adding a large negative bias to the scores with which other patches attend to them. The selected patches are thus encoded without attending to them. \sys then discards the tokens of the unselected patches and passes the rest, each keeping its original position on the patch grid, to the language model. The result is as if the unselected patches had been removed before encoding, though vision encoding itself costs the same as before; the savings come in prefill.

Although the language model's context length is also fixed, at 4,096 tokens (\secref{sec:impl}), fewer visual tokens still shorten prefill. The model processes its input in 128-token chunks rather than all at once, as is common for LLM inference on mobile NPUs~\cite{xu2025fast}, and computes only the chunks that contain input tokens: a 1,000-token input takes eight chunks (1,024 tokens) rather than the full 4,096.

%% file: 03-3_Action_Prediction.tex
\subsection{Direct Action Prediction}
\label{sec:action_prediction}

Bypassing decoding requires a VLM to directly predict the action type and, where needed, the target location without generating them as text. In this spirit, GUI-Actor~\cite{NEURIPS2025_16130af9} shows that a target location need not be spelled out as coordinates: it emits a special token whose hidden state selects the target among the visual tokens. As a grounding method, however, it replaces only the coordinates within the generated response, and the rest, such as the action type and any reasoning, is still decoded as text. \sys instead removes text generation from action selection altogether. It appends two learnable tokens to the input, and dedicated heads predict the action type and target location from a single prefill, leaving decoding only for actions that take a text argument.

Figure~\ref{fig:model} shows the architecture of \sys, built on a Qwen2.5-VL-3B backbone. The two learnable tokens follow the visual tokens in the input: a \textit{location token}, used to decide where to act, and an \textit{action token}, used to decide what to do. Prefill processes them with the rest of the input, and at the end of this pass, the location head and the action head predict the action from their final-layer hidden states through a sequence of decisions. \sys first decides whether the action requires a target location (e.g., clicking) or not (e.g., navigating back). If so, it selects the target location and then chooses the action type based on it; otherwise, it chooses the type directly. Most steps end here, but when the typing action is chosen, \sys proceeds to decoding, since it requires a text argument. The same prefill also compresses the current step into a few dozen history tokens for later steps (\secref{sec:compact_history}).

\subtopic{Action Category Selection.}
\sys's action gate first decides the action category, which determines how the rest of the action is predicted: \textit{location-based}, requiring a target location, or \textit{location-free}. Among the 11 actions \sys supports, five are lo\-ca\-tion-based: \texttt{click} and \texttt{scroll} in each of four directions. The other six are location-free: \texttt{type},\footnote{\texttt{type} enters text into the focused input field and needs no target location.} \texttt{back}, \texttt{home}, \texttt{enter}, \texttt{finish}, and \texttt{impossible}, the last two ending the task as completed or infeasible. The gate decides from $\tilde{h}_{\mathrm{act}}$, the action token's final-layer hidden state, augmented with the history of past steps (\secref{sec:compact_history}). A multilayer perceptron (MLP), $M_{\mathrm{gate}}$, followed by a sigmoid maps $\tilde{h}_{\mathrm{act}}$ to the probability of the location-based category. If it is below 0.5, \sys skips target selection, and a second MLP, $M_{\mathrm{free}}$, classifies $\tilde{h}_{\mathrm{act}}$ into one of the six location-free actions. Otherwise, \sys selects the target location, on which the choice among the five location-based actions depends.

\subtopic{Target Location Selection.}
For a location-based action, the location head selects the target location among the retained patches. The idea is to treat the location token as a query asking where to act and to score each patch by how well its visual token answers that query; the best-matching patch becomes the target. Let $\tilde{h}_{\mathrm{loc}}$ denote the final-layer hidden state of the location token, augmented with history as with $\tilde{h}_{\mathrm{act}}$, and $v_j$ that of the visual token of retained patch $j$. Concretely, two MLPs map them to a query $q = M_{\mathrm{query}}(\tilde{h}_{\mathrm{loc}})$ and keys $k_j = M_{\mathrm{key}}(v_j)$, each split into $H$ heads of dimension $d$, and \sys scores each patch by the attention score averaged over the heads, $\mathrm{score}(j) = \frac{1}{H} \sum_{r=1}^{H} q^{(r)\top} k_{j}^{(r)} / \sqrt{d}$, where $H = 8$ and $d = 256$ are set empirically. \sys then selects the patch $j^{*}$ with the highest score and uses the screen coordinates of its center as the target location. Beyond avoiding decoding, selecting among patches can help accuracy: the model need not translate a location into digit tokens, where a single wrong digit moves the click.

For a target element to be selectable, it must contain the center of at least one retained patch. We assess this coverage across all clickable UI elements in MAB, AndroidWorld, AndroidLab, and AndroidControl. In the first three, every element contains at least one patch center both before and after token reduction; in AndroidControl, 98.3\% do so before and 98.2\% after. Patch centers thus cover nearly all clickable elements, and token reduction barely changes this.

\subtopic{Action-Type Prediction.}
With the target location selected, the action head determines the specific location-based action from both the action token, which has attended to the whole screen, and what lies at the target. We choose this order so that the classifier can focus on the content at the target when deciding the action. \sys therefore concatenates $\tilde{h}_{\mathrm{act}}$ with the hidden states of the selected patch $j^{*}$ and its neighbors in the surrounding 3$\times$3 region, and classifies the result with an MLP, $M_{\mathrm{loc}}$, into one of the five location-based actions. Neighbors that are missing, either removed by token reduction or outside the patch grid, are filled with zeros. All of these decisions use hidden states from the same prefill, so selecting an action requires no additional pass of the language model. The heads are also lightweight, built from small MLPs over these hidden states; we report their overhead in \secref{sec:eval_overall}.

\subtopic{On-Demand Text Decoding.} 
\sys decodes text only when the chosen action is \texttt{type}, the one action that takes a text argument. Since this text is open-ended, \sys generates it with the language model, using an aLoRA adapter~\cite{NEURIPS2025_4d0b6303} trained for this purpose. We choose aLoRA because, unlike a standard LoRA adapter, its weights take effect only from a designated prompt onward, so the KV cache of the preceding tokens remains valid. \sys thus appends a 19-token prompt asking for the text to type, activates the adapter from that prompt, prefills only this prompt on top of the existing KV cache, and decodes until an end-of-sequence token.

%% file: 03-4_History_Embedding.tex
\subsection{Compact History Representation}
\label{sec:compact_history}

Token reduction and direct action prediction make each step cheap, but the history that later steps rely on can erode these savings. Existing agents carry this history as past screenshots or text summaries; for example, UI-TARS-2B~\cite{YuQi25} feeds back the previous four screenshots with its earlier thoughts and actions, and V-Droid~\cite{dai2026v} updates a text summary (i.e., \textit{working memory}) after each step. Past screenshots, however, can add more visual tokens to prefill than the current screen itself, and text summaries can require additional decoding. \sys instead keeps each past step as a few dozen history tokens that summarize its screen. It writes these tokens in the same prefill that predicts the action, requiring no additional language-model pass. Moreover, since each step adds little to the input, \sys accumulates past steps rather than keeping only the most recent ones.

\subtopic{Writing History.} 
To write a step's history within the same prefill, \sys appends 30 learnable history tokens\footnote{We set this number empirically and examine its effect in Appendix~\ref{app:history}.} to the input after the action token, so that prefill processes them with the rest of the input. The history head then turns them into a summary of the current screen, which replaces the screen in later steps. To do so, each history token acts as a query that gathers from the visual tokens what is worth remembering about the screen. Let $z_i$ denote the final-layer hidden state of the $i$-th history token. The head computes $w_i = z_i + \gamma \cdot \mathrm{CrossAttn}(z_i, V)$, where the cross-attention uses $z_i$ as the query and the hidden states $V = \lbrace v_j \rbrace$ of the visual tokens as keys and values, and $\gamma$ is a learnable scalar controlling how much attended content is added. \sys passes the refined history tokens, $\lbrace w_i \rbrace_{i=1}^{30}$, to later steps as part of this step's history. During training, the history tokens and the history head learn what to retain from the action losses of later steps, which are backpropagated to them (\secref{sec:impl}).

\subtopic{Reading History.}
A later step uses the history twice: first as part of the backbone's input, and then, at the end of the prefill pass, through an additional cross-attention with the action and location tokens. To this end, \sys first places each past step's history tokens in the input, in chronological order before the current screen, mapping them into the input embedding space with a small adapter. These tokens carry only what the screen showed, not what the agent did. \sys therefore also attaches the executed action to each step's history tokens as text: its type, along with its coordinates or text argument if any, written out from the result of that step without additional decoding. In our benchmarks, each past step adds at most 85 tokens, compared with up to 817 visual tokens for a past screenshot at 540$\times$1200, so the history of many steps can fit within the context (\secref{sec:impl}).

At the end of the prefill pass, separate cross-attention modules let the action and location tokens attend to the history alone. This provides a dedicated path for retrieving past observations and actions, supplementing the context already incorporated by the backbone. Let $h_{\mathrm{act}}$ denote the final-layer hidden state of the action token, and $\mathcal{H}$ the final-layer hidden states at the history positions in the input. \sys computes $\tilde{h}_{\mathrm{act}} = h_{\mathrm{act}} + \mathrm{CrossAttn}(h_{\mathrm{act}}, \mathcal{H})$, where the cross-attention uses $h_{\mathrm{act}}$ as the query and $\mathcal{H}$ as keys and values, and obtains $\tilde{h}_{\mathrm{loc}}$ in the same way. These are the history-augmented states that the location and action heads of \secref{sec:action_prediction} take as input.

%% file: 04_Implementation.tex
\section{Implementation}
\label{sec:impl}

We implement \sys on top of Qwen2.5-VL-3B-Instruct~\cite{ShBa25} and deploy it on a Samsung Galaxy S26 Ultra.

\subtopic{Model and Training.}
\sys adds 153.5\,M parameters to the backbone, 4.1\% of its size. We train \sys in two phases without token reduction, fine-tuning the language model with the added modules while keeping the vision encoder frozen. The first phase warms up single-step prediction without history on the training split of AndroidControl~\cite{li2024effects} with low-level instructions. The second phase trains on whole trajectories: the model processes its steps in order, each receiving the history written by earlier ones, and the losses of later steps are backpropagated through this history. It uses 18,213 trajectories from AndroidControl with high-level instructions, AMEX~\cite{chai2025amex}, AITZ~\cite{zhang2024android}, DigiData~\cite{sun2025digidata}, and OpenMobile~\cite{cheng2026openmobile}, excluding those with actions outside our action space or from ill-formed tasks. The action-prediction loss combines a binary cross-entropy for the action gate with a cross-entropy for $M_{\mathrm{free}}$ or $M_{\mathrm{loc}}$, whichever matches the ground-truth action's category; location-based actions add a cross-entropy over patches with a Gaussian target centered at the ground-truth location. The aLoRA adapter is trained with a separate token-level cross-entropy on the typed text. Training takes about 38 hours on one RTX PRO 6000 GPU. Appendix~\ref{app:modules} details the added modules and the training setup.

\begin{figure*}[t]
    \centering
    \includegraphics[width=0.97\linewidth]{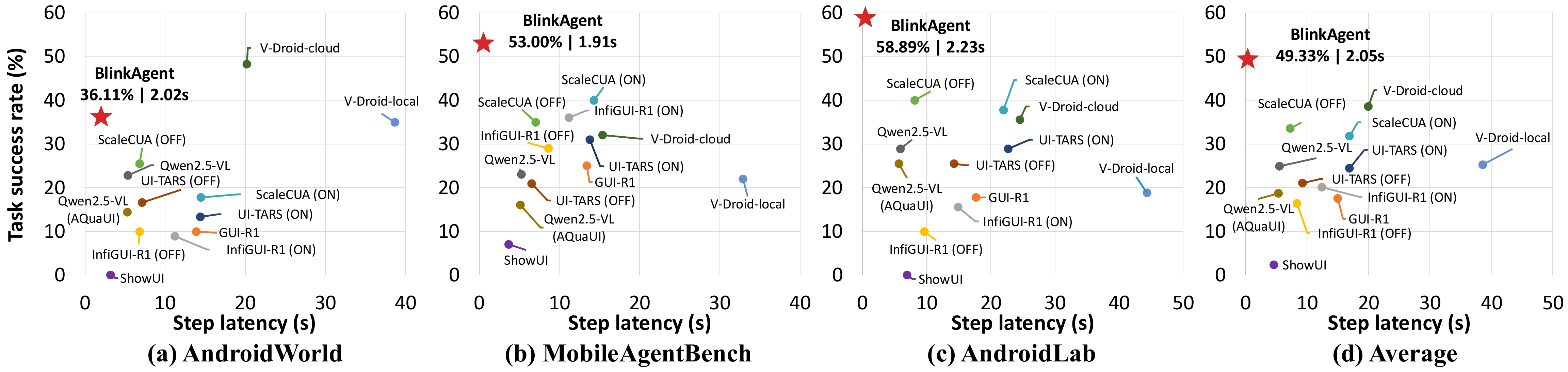}
    \vspace{-1.0em}
    \caption{Task success rate versus per-step latency on three benchmarks.}
    \vspace{-1.0em}
    \label{fig:eval_overall}
\end{figure*}

\subtopic{On-Device Deployment.}
We compile \sys for the NPU with the Qualcomm AI Runtime (QAIRT) SDK~\cite{qairt}. The backbone is quantized to integers, with 8-bit weights and 16-bit activations, whereas the added heads and the aLoRA adapter use 16-bit floating point. Because compilation fixes all input shapes, we set the vision encoder's input to the screenshot resolution of each benchmark (\secref{sec:eval}) and the language model's context length to 4,096 tokens, which accommodates long tasks: 33 steps even under a pessimistic scenario (Appendix~\ref{app:context}). Within this context, the model prefills its input in 128-token chunks and computes only those that contain input tokens (\secref{sec:token_reduction}), mitigating the overhead of the fixed shapes. Across steps, \sys uses prefix caching~\cite{gim2024prompt}: since it only appends to its history (\secref{sec:compact_history}), each step reuses the KV cache of the earlier input and prefills only the latest step's history and the current input.

\subtopic{Agent Runtime.} 
The agent runs entirely on the phone. Its main loop handles observation, model invocation, and action execution, running inference on the NPU through ExecuTorch's QNN backend~\cite{nachin2026executorch}. At each step, the agent captures a 1080$\times$2400 screenshot with the \texttt{screencap} utility, resizes it to 540$\times$1200, and collects the accessibility tree through Android's UiAutomation. It then runs token selection (\secref{sec:token_reduction}) on the CPU, invokes the model, and injects the action with the \texttt{input} utility; for \texttt{type}, it instead sets the focused field's text with the accessibility action \texttt{ACTION\_SET\_TEXT}. Finally, it waits 2 seconds for the GUI to update.

%% file: 05_Evaluation.tex
\section{Evaluation}
\label{sec:eval}

\subsection{Experimental Setup}

\subtopic{Benchmarks and Metrics.} 
We use three benchmarks, excluding question-answering tasks, as \sys has no action for answering in text (\secref{sec:action_prediction}). This leaves all 100 tasks in MAB~\cite{wang2024mobileagentbench}, 90 of 116 in AndroidWorld~\cite{ICLR2025_01a83bc2}, and 90 of 138 in AndroidLab~\cite{xu2025androidlab}, where we also drop two tasks made infeasible by benchmark errors. Agents receive 540$\times$1200 screenshots, or 720$\times$1560 on AndroidLab to preserve its aspect ratio. We report the task success rate from each official checker; for AndroidLab, we fix errors in its evaluation code and require the agent to finish explicitly. We also report the mean per-step latency on the phone, from the screenshot's arrival until the action is determined.

\subtopic{Baselines.} 
We compare \sys with on-device agents built on small VLMs: UI-TARS-2B~\cite{YuQi25}, ScaleCUA-3B~\cite{ZhLi26}, and InfiGUI-R1-3B~\cite{YuLi25}, each with and without reasoning (marked ON and OFF); GUI-R1-3B~\cite{luo2025gui}, which always reasons; and Qwen2.5-VL-3B~\cite{ShBa25} and ShowUI-2B~\cite{lin2025showui}, which emit only the action. Two baselines use GUI-specific token reduction: ShowUI-2B has its own built in, and we apply AQuaUI~\cite{li2026aquaui} to a variant of Qwen2.5-VL-3B, marked (AQuaUI). We also include V-Droid~\cite{dai2026v}, which verifies each candidate action with a prefill-only pass of an on-device 8B language model but decodes its history updates and text arguments with a cloud model. We run it with GPT-6-Luna as a cloud-assisted reference (V-Droid-cloud), and add a fully on-device variant (V-Droid-local) that uses Qwen3-4B-Instruct~\cite{yang2025qwen3} instead. Its two models do not fit in memory together, so they are swapped at every step.

\subtopic{Deployment.} 
All agents run on the Galaxy S26 Ultra's NPU under the same deployment as \sys (\secref{sec:impl}): 8-bit weights, 16-bit activations, a 4,096-token context, 128-token prefill chunks, and prefix caching. The exceptions are UI-TARS-2B, which uses an 8,192-token context to hold its four past screenshots, and V-Droid, which keeps its original 4-bit weights, as its 8B model would not otherwise fit.

\subtopic{Measurement.} 
The benchmarks rely on an Android emulator to initialize app states and check task completion, so we run it on a host machine and forward each screenshot and accessibility tree to the phone, which performs all agent computation and measures latency. The end-to-end (\secref{sec:eval_overall}) and runtime overhead (\secref{sec:eval_overhead}) experiments instead run entirely on the phone. To avoid thermal throttling, we wait 20 seconds between tasks with the phone in a cooler-warmer unit, so each task starts with the application processor (AP) at 35\,$^\circ$C. Each task is run three times and averaged.

\subsection{Overall Performance}
\label{sec:eval_overall}

\subtopic{Task Success Rate and Latency.}
Figure~\ref{fig:eval_overall} plots task success rate against per-step latency on each benchmark, with (d) averaging the three. On all three benchmarks, \sys is the fastest and most accurate on-device agent. On average, it takes 2.05\,s per step, 2.2$\times$ faster than the fastest baseline, and succeeds on 49.33\% of tasks, 10.7 percentage points above the most accurate baseline. The fastest baseline is ShowUI-2B, but its success rate is 47.0 points lower. ScaleCUA-3B, both ON and OFF, is the most accurate on-device agent after \sys, because it fine-tunes Qwen2.5-VL on 17.1M GUI grounding examples and 67K trajectories, far more than \sys uses. It is, however, 3.6$\times$ (OFF) and 8.2$\times$ (ON) slower. V-Droid-cloud also outperforms the on-device baselines in success rate, because it uses a larger 8B model and updates its history in the cloud, yet remains below \sys on average. It is also far slower, since many candidates require several prefill passes even when batched. V-Droid-local is less accurate and slower still, because a smaller model replaces the cloud model and the two are swapped in memory every step.

\begin{figure}[t]               
    \centering
    \includegraphics[width=0.97\linewidth]{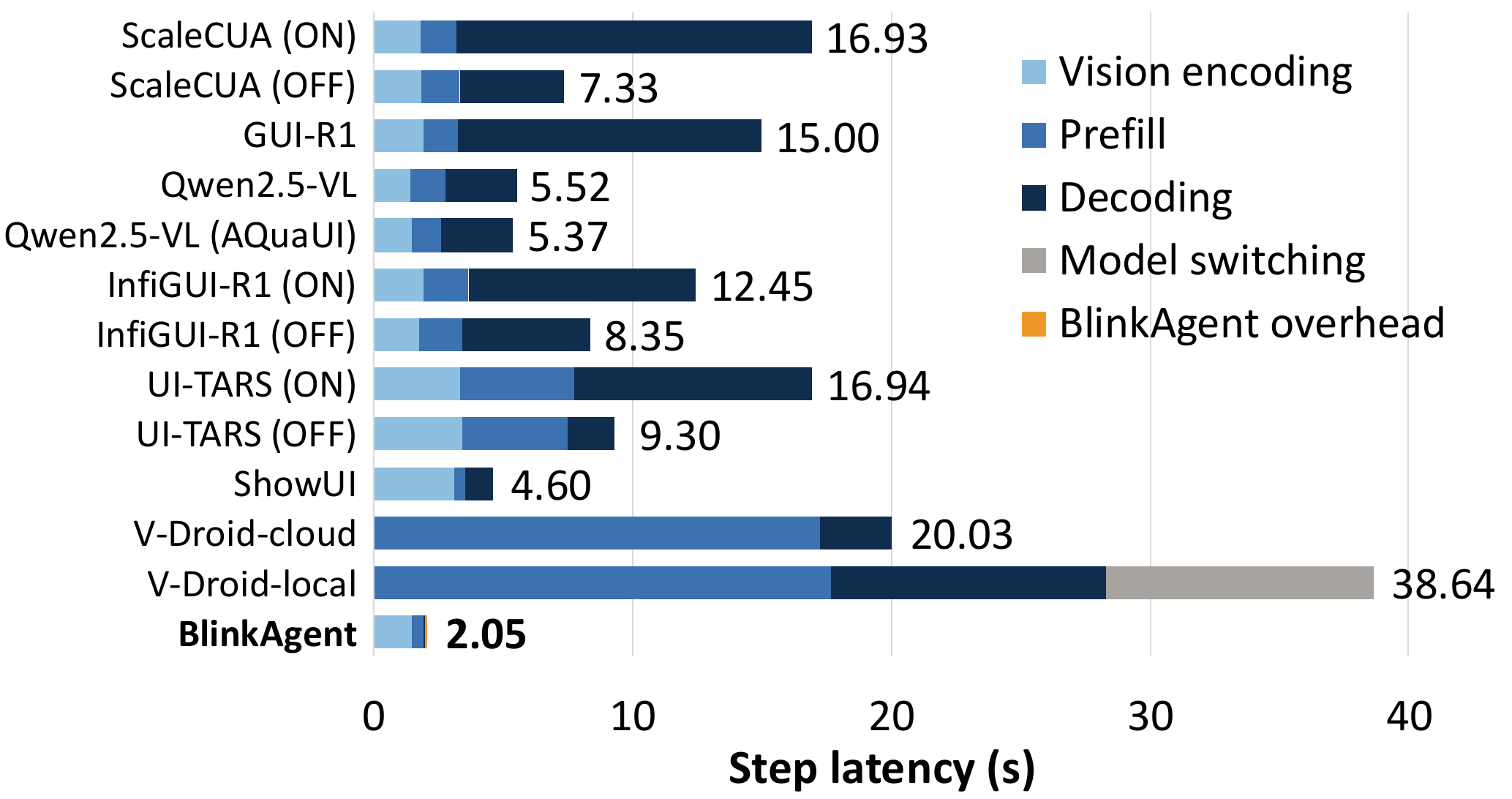}
    \vspace{-1.2em}
    \caption{Per-step latency breakdown.}
    \vspace{-2.0em}
    \label{fig:eval_breakdown}
\end{figure}

\subtopic{Latency Breakdown.}
To locate this speedup, we break down the per-step latency by stage, averaged over the benchmarks, as shown in Figure~\ref{fig:eval_breakdown}. Decoding dominates in most baselines but nearly disappears in \sys, where only typing steps decode. \sys also shortens prefill to 0.48\,s, up to 9.2$\times$ shorter than in the baselines. ShowUI-2B, the next fastest agent, has the shortest prefill and decoding among the baselines, because it reduces visual tokens and emits only short actions, yet its success rate is far lower, as seen above. The overhead of \sys, from token reduction and the modules added to the backbone, is only 85.2\,ms per step, less than decoding one token (97.8\,ms). Most of the remaining latency now lies in vision encoding (\secref{sec:discussion}).

\begin{figure}[t]               
    \centering
    \includegraphics[width=0.97\linewidth]{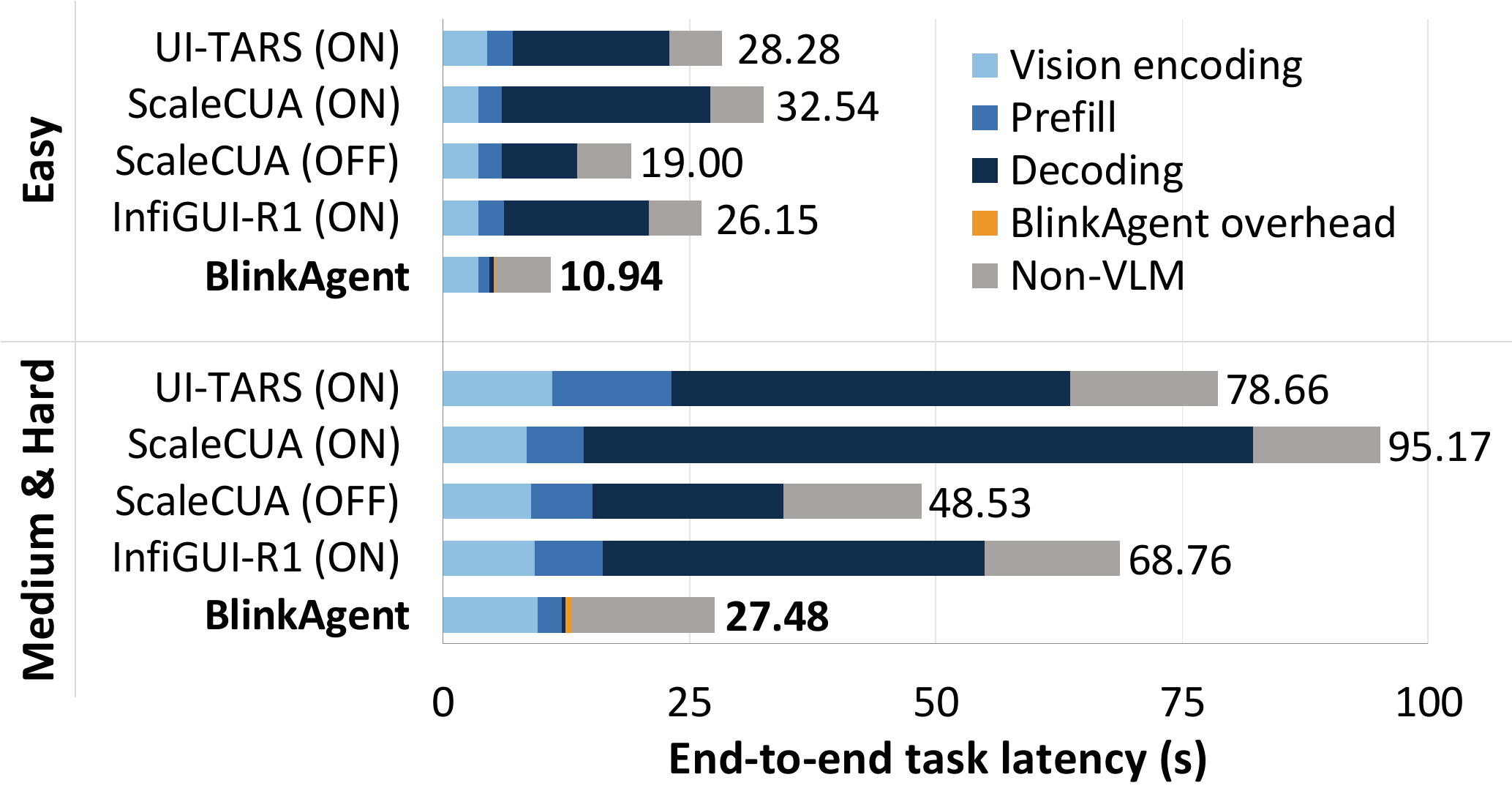}
    \vspace{-1.0em}
    \caption{End-to-end task latency by task difficulty.}
    \vspace{-1.0em}
    \label{fig:eval_e2e}
\end{figure}

\subtopic{End-to-End Task Latency.}
We finally examine how the per-step speedup translates into end-to-end task latency. We run \sys on the ten MAB tasks of \secref{sec:analysis} and compare it with the same three reasoning agents and ScaleCUA-3B (OFF), the only baseline without reasoning that completes all ten tasks. As Figure~\ref{fig:eval_e2e} shows, \sys completes the easy and the harder tasks 1.74--3.46$\times$ faster than the baselines. About half of its task latency now lies outside the VLM, mostly in the 2-second wait after each action.

\begin{figure}[t]               
    \centering
    \includegraphics[width=0.97\linewidth]{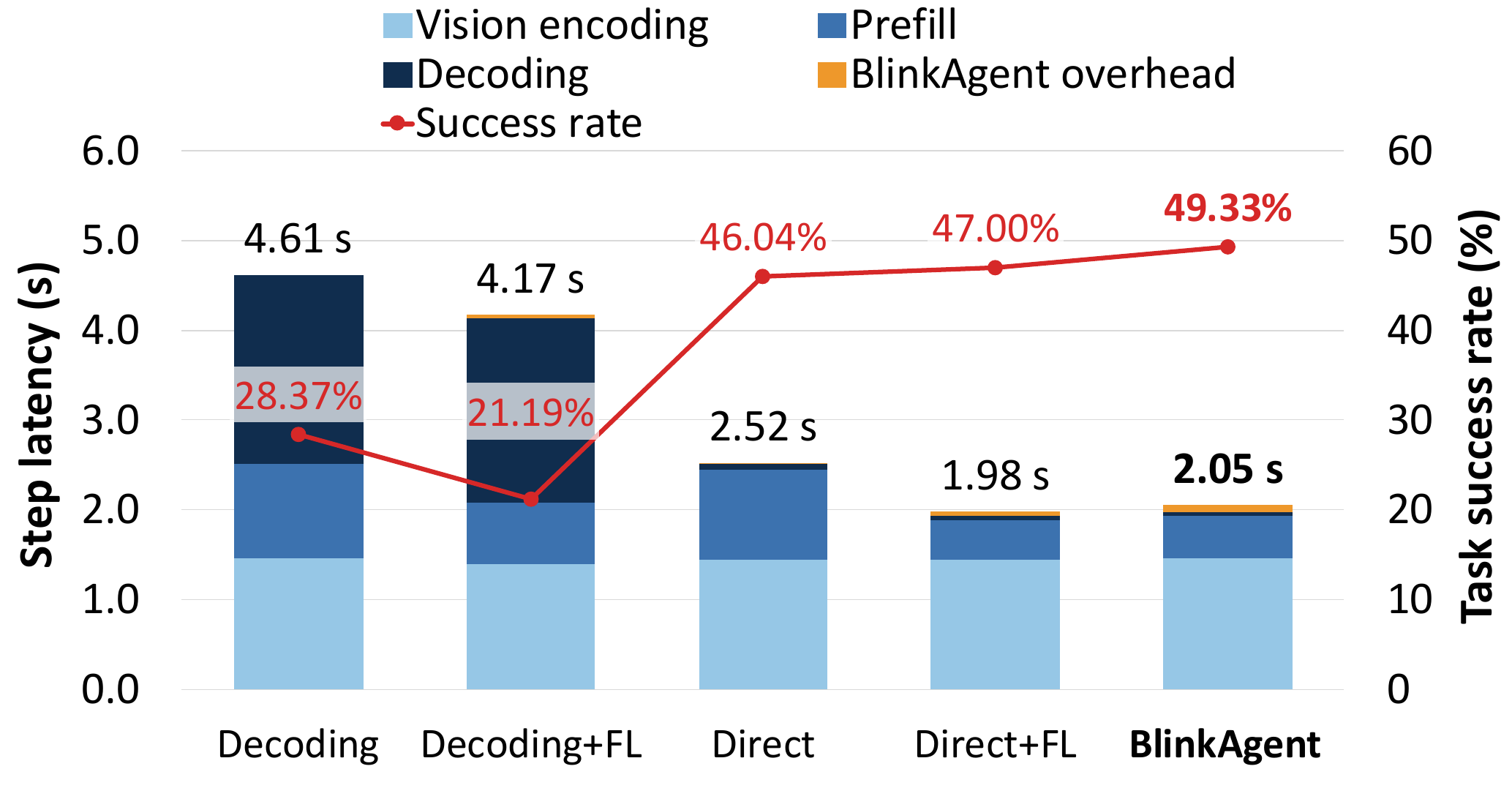}
    \vspace{-1.5em}
    \caption{Contribution of each component.}
    \vspace{-1.5em}
    \label{fig:eval_ablation}
\end{figure}

\subsection{Component Analysis}
\label{sec:eval_component}

\subtopic{Ablation Study.}
To quantify each component's contribution, we compare five variants of Qwen2.5-VL-3B fine-tuned on our training data (\secref{sec:impl}), by success rate and per-step latency averaged over the benchmarks. \vDec decodes the action as text, as Qwen2.5-VL does, and \vDir uses direct action prediction. \vDecFL and \vDirFL add our token reduction (FL, for facility location) without retraining, and \sys adds compact history to \vDirFL. All but \sys carry history as in Qwen2.5-VL: the executed actions, written out as text from each step's result without decoding.

As shown in Figure~\ref{fig:eval_ablation}, direct action prediction contributes the most. \vDir is 1.8$\times$ faster than \vDec, as it removes decoding from most steps (\secref{sec:eval_overall}). It is also far more accurate: fine-tuning alone raises the success rate of the pretrained Qwen2.5-VL-3B (24.89\% in Figure~\ref{fig:eval_overall}) by only 3.5 percentage points (\vDec), whereas direct action prediction adds another 17.7 (\vDir). This suggests that most of the accuracy gain comes from the action-prediction design rather than the training data alone. To examine this further, we analyze the 62 tasks that \vDir completes but \vDec fails in the first run. For each, we identify the first action error from which \vDec does not recover and classify it by checking, in order, whether the action type, target location, or text argument is incorrect. Of these, 12 (19.4\%) are action-type errors and 50 (80.6\%) location errors; none are text-argument errors. This is consistent with the benefit of a constrained output space: \vDec must both decide the action and express it as text using the full vocabulary. \vDir only has to decide it, choosing the type from a small action set and the target from the screen's visual tokens.

Direct action prediction also preserves accuracy better under token reduction. FL shortens prefill in both cases but lowers the success rate by 7.2 points under \vDec, whereas under \vDir it rises slightly. Compact history then raises the success rate by 2.3 points at little cost in latency, as each past step adds at most 85 tokens.

\begin{figure}[t]               
    \centering
    \includegraphics[width=0.97\linewidth]{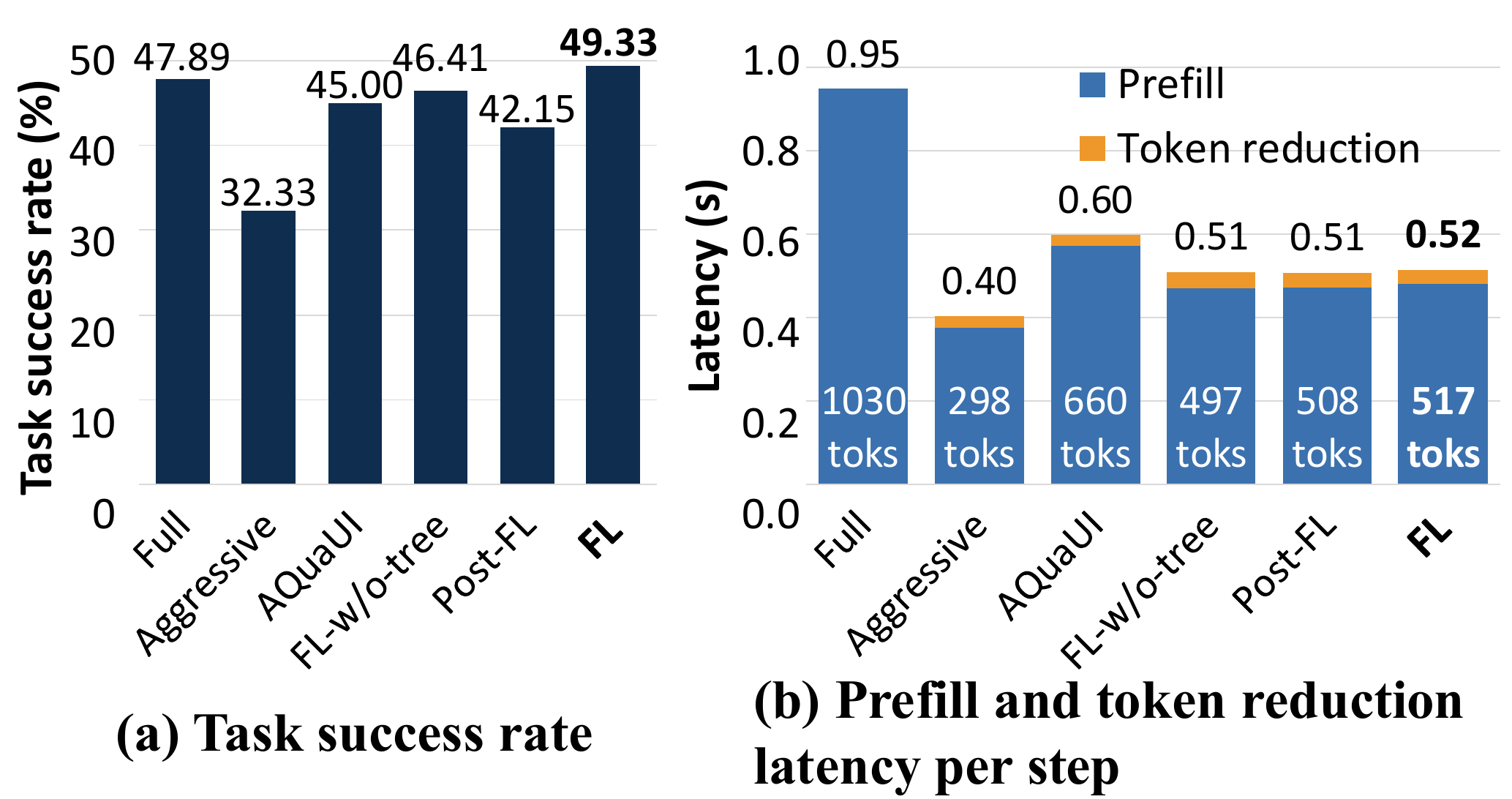}
    \vspace{-1.0em}
    \caption{Comparison of token reduction methods.}
    \vspace{-2.0em}
    \label{fig:eval_reduction}
\end{figure}

\subtopic{Effect of Token Reduction.}
We next evaluate the effectiveness of \fl, keeping all other components of \sys unchanged. We compare it with five alternatives: \full applies no reduction; \aggressive removes every patch that is pixel-identical to an adjacent one, discarding uniform regions entirely; \aqua~\cite{li2026aquaui} recursively splits the screenshot into regions based on pixel-level detail, finer where the detail is dense, and keeps one token per region; \notree applies \fl within the same 4$\times$4 windows, without grouping patches by UI element; and \post uses the same patch selection as \fl but omits attention masking in the vision encoder.

Figure~\ref{fig:eval_reduction} shows each method's task success rate, prefill time, reduction overhead, and number of retained visual tokens, averaged over the three benchmarks. \fl achieves the highest success rate among the reduction methods. \aggressive keeps the fewest tokens but has by far the lowest success rate, as it leaves no representative for the regions it removes. \aqua, also pixel-based, is conservative instead: it keeps more tokens than \fl, yet is still less accurate, as pixel-level cues do not reliably indicate which tokens belong to the same UI element. \notree keeps about as many tokens as \fl but is less accurate, suggesting that the accessibility tree improves which tokens are kept rather than how many. \post also keeps as many tokens but is even less accurate, likely because the content its retained tokens absorbed from the removed ones blurs what each token represents.

\begin{figure}[t]               
    \centering
    \includegraphics[width=0.97\linewidth]{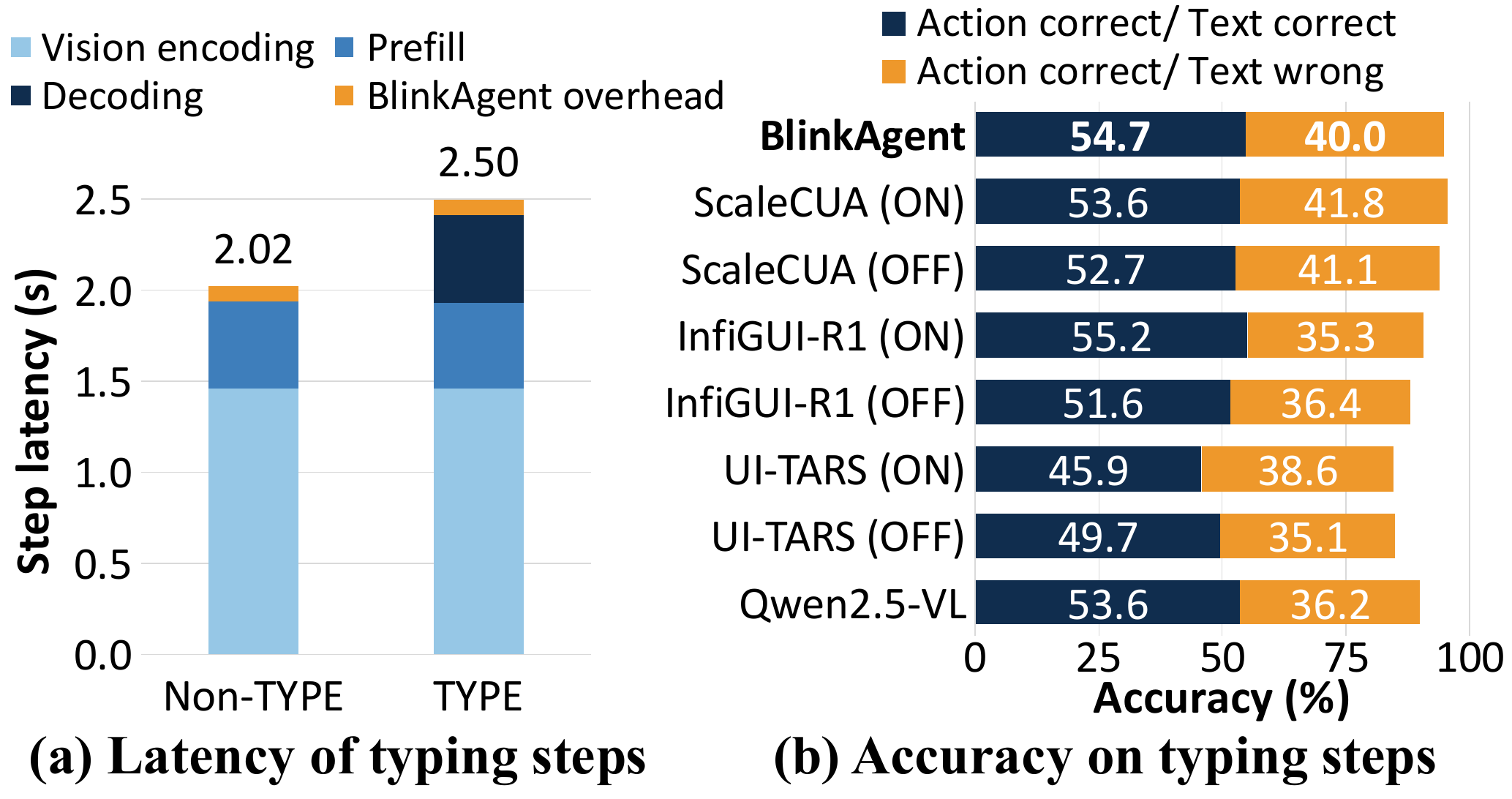}
    \vspace{-1.0em}
    \caption{Effect of on-demand text decoding.}
    \vspace{-1.0em}
    \label{fig:eval_alora}
\end{figure}

\subtopic{Effect of On-Demand Decoding.}
We examine the cost of generating only the text argument with aLoRA, and whether it is as accurate as writing the whole action. Figure~\ref{fig:eval_alora}(a) divides the per-step latency of \sys in Figure~\ref{fig:eval_breakdown} by whether a step types text. A typing step takes only 0.48\,s longer, because \sys prefills just the 19-token prompt and generates only the text argument, averaging 4.3 tokens. As typing steps are only 6.12\% of steps across the benchmarks, excluding them would lower the average only to 2.02\,s.

For accuracy, we take the 632 AndroidControl test steps whose ground-truth action is \texttt{type}; these recorded steps give every agent identical inputs. We compare \sys with ScaleCUA-3B, InfiGUI-R1-3B, and UI-TARS-2B, each ON and OFF, and Qwen2.5-VL-3B. Figure~\ref{fig:eval_alora}(b) shows each agent's accuracy on these steps: in predicting \texttt{type} as the action type, and in also matching the text argument exactly. \sys is on par with the baselines in both: it gets the action and the text argument right on 54.7\% of the steps, second only to InfiGUI-R1-3B (ON). On-demand text decoding thus adds little latency and costs no text accuracy.

\begin{figure}[t]               
    \centering
    \includegraphics[width=0.97\linewidth]{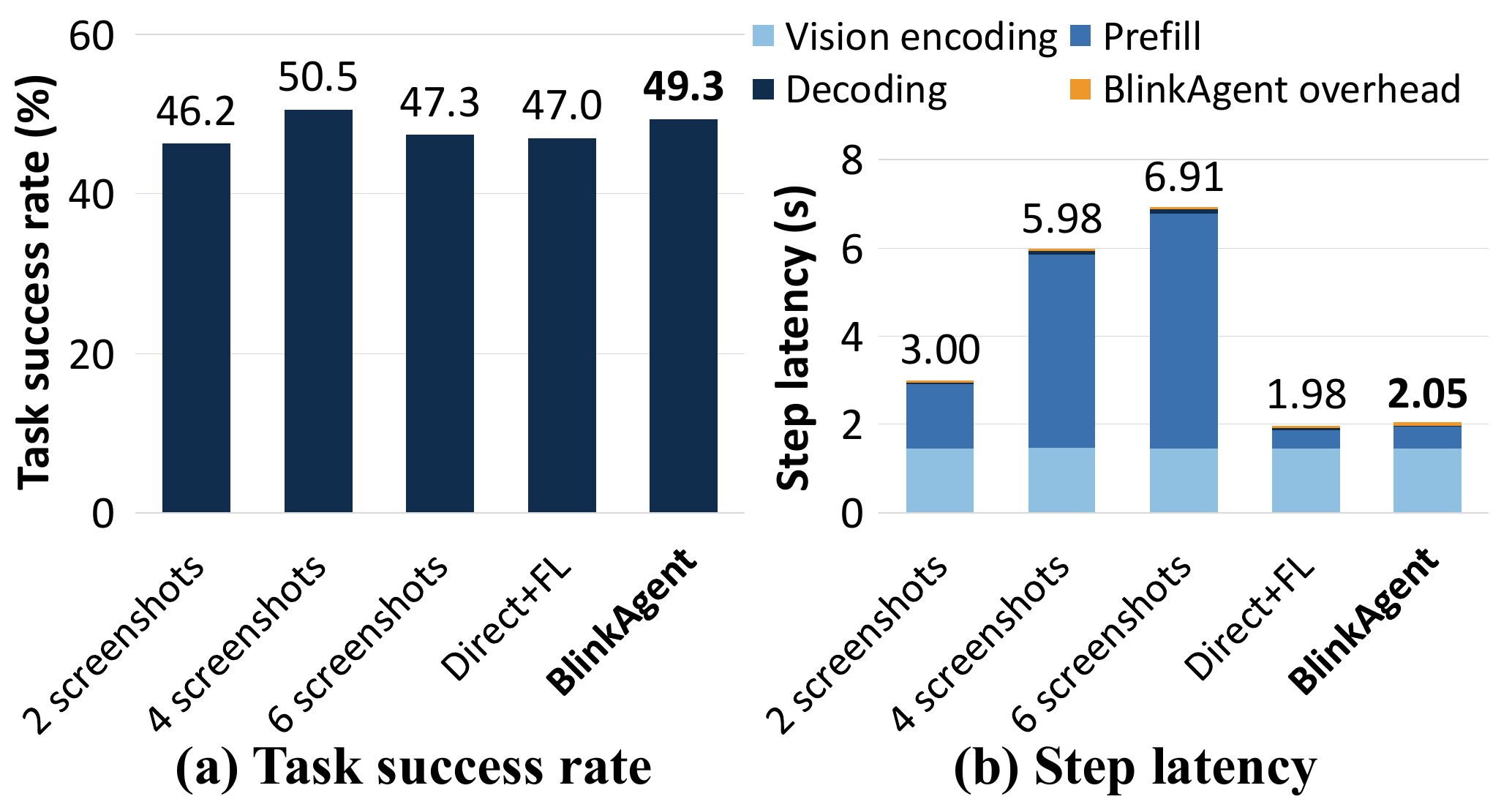}
    \vspace{-1.0em}
    \caption{Comparison of history representations.}
    \vspace{-1.0em}
    \label{fig:eval_history}
\end{figure}

\subtopic{Effect of Compact History.}
We finally compare compact history with \vDirFL, which keeps only the executed actions as history, and with variants of \sys that replace the history tokens with the previous two, four, or six screenshots. Those with four and six screenshots require a context length of 8,192 tokens to run the benchmarks; the others use 4,096. Figure~\ref{fig:eval_history} shows their task success rate and per-step latency, averaged over the benchmarks. Compact history improves on \vDirFL by 2.3 percentage points at nearly the same latency. It also comes close to the best screenshot-based variant at a fraction of its cost: four screenshots are 1.2 points more accurate than \sys but 2.9$\times$ slower, because every past screenshot adds hundreds of visual tokens to prefill, and the larger context doubles the fixed-size KV cache each prefill chunk attends over. Two and six screenshots are slower than \sys yet about as accurate as \vDirFL. Appendix~\ref{app:history} examines the number of history tokens per step.

\subsection{Runtime Overhead} 
\label{sec:eval_overhead}

We now measure the runtime cost of \sys: memory use, energy consumption, and temperature. We run the ten MAB tasks of \secref{sec:analysis} consecutively, entirely on the phone. We compare \sys with ScaleCUA-3B, ON and OFF, the most accurate on-device baseline at a latency comparable to the others (Figure~\ref{fig:eval_overall}). Unlike in the other experiments, we do not wait between tasks and use the cooler-warmer unit only to set the AP to 35\,$^\circ$C before each run, so that the temperature reflects each agent's own load. We report peak memory as the proportional set size (PSS) of the agent process plus the buffers it shares with the NPU, counting their overlap once. For energy, we sample the battery current and voltage with Perfetto~\cite{perfetto} every 400\,ms and integrate the power over the ten tasks; this covers the whole device, not individual components. For temperature, we read the AP's sensor through the Android Thermal HAL~\cite{androidthermal} every 500\,ms and report its average and peak.

As Table~\ref{tab:eval_overhead} shows, \sys uses 0.66\,GB more memory than ScaleCUA-3B, built on the same backbone, partly because of the modules it adds (Appendix~\ref{app:modules}). In return, it consumes 2.0$\times$ (ON) and 1.3$\times$ (OFF) less energy than ScaleCUA-3B, because it finishes sooner. The shorter run also keeps the phone cooler on average: the AP averages 48.4\,$^\circ$C with \sys, 3.4\,$^\circ$C (ON) and 1.0\,$^\circ$C (OFF) below ScaleCUA-3B, while its peak is comparable. Overall, \sys trades about 10\% more memory for faster execution, lower energy consumption, and a cooler phone on average.

\begin{table}[t]
    \centering
    \footnotesize
    \setlength{\tabcolsep}{4pt}
    \caption{Runtime overhead over ten consecutive tasks.}
    \vspace{-1.0em}
    \label{tab:eval_overhead}
    \begin{adjustbox}{max width=\linewidth}
    \begin{tabular}{lrrrrr}
        \toprule
         & Time & Peak mem. & Energy & \multicolumn{2}{c}{AP temp. ($^\circ$C)} \\
        \cmidrule(lr){5-6}
        Agent & (s) & (GB) & (kJ) & Avg. & Peak \\
        \midrule
        ScaleCUA-3B (ON)  & 731.63 & \textbf{6.36} & 5.81 & 51.76 & 54.30 \\
        ScaleCUA-3B (OFF) & 490.57 & \textbf{6.36} & 3.79 & 49.41 & \textbf{52.70} \\
        \textsf{\footnotesize{BlinkAgent}}              & \textbf{347.97} & 7.02 & \textbf{2.92} & \textbf{48.38} & 52.90 \\
        \bottomrule
    \end{tabular}
    \end{adjustbox}
    \vspace{-1.5em}
\end{table}

%% file: 06_Discussion.tex
\section{Discussion}
\label{sec:discussion}

\subtopic{Vision Encoding Bottleneck.}
With prefill and decoding reduced, vision encoding accounts for about 70\% of a step in \sys (Figure~\ref{fig:eval_breakdown}). \sys leaves this stage unchanged: although it identifies redundant patches before encoding, the encoder runs with a fixed input shape on the NPU and still processes all of them (\secref{sec:token_reduction}). Reducing this cost calls for techniques orthogonal to ours, such as more efficient encoders~\cite{vasu2025fastvlm} and token merging inside the encoder~\cite{bolya2023token}. Both are compatible with \sys in principle, although a new encoder would require retraining the model.

\subtopic{Tasks Beyond the Current Scope.} \sys currently executes a single task whose outcome is a sequence of GUI actions. It has no action for answering in text, so we exclude question-answering tasks (\secref{sec:eval}). However, such an action could reuse on-demand text decoding, as for \texttt{type}. \sys also does not support multi-turn interaction, where follow-ups depend on earlier instructions. Compact history alone may not suffice, since a follow-up can refer to details that a few dozen tokens per step do not preserve. Keeping the KV cache across tasks is an alternative, but it grows with every step, straining memory and the fixed 4,096-token context. Making this practical would require KV-cache merging or compression tailored to agent behavior, which we leave for future work.

\subtopic{Reliance on the Accessibility Tree.}
Token reduction in \sys relies on the accessibility tree, which can be missing in apps that render their own UI, such as games. To degrade gracefully in such cases, \sys could fall back to grouping patches by window alone, which costs only 2.9 percentage points of success rate in our evaluation (\notree in \secref{sec:eval_component}). When the tree instead covers only part of the screen, the uncovered regions are treated as background and still receive representatives (\secref{sec:token_reduction}).

\subtopic{Generality Across Backbones and Devices.}
We evaluate \sys on one backbone, Qwen2.5-VL-3B, and one device, the Galaxy S26 Ultra, but its design is tied to neither. It requires only a patch-based vision encoder and a language model with accessible hidden states and KV cache, as in most recent VLMs; porting it requires training the added modules with the new backbone (\secref{sec:impl}). On other devices, absolute latency will differ, but the savings should carry over, as they come from fewer tokens and decoding passes, not a particular NPU.

%% file: 07_Related_Work.tex
\section{Related Work}

\subtopic{Mobile GUI Agents.}
Many mobile GUI agents select actions with large cloud-hosted models~\cite{ChZh25, wen2024autodroid, wang2024mobile, JuWa24, wang2025mobile}. They are accurate but inherit cloud inference's privacy, cost, and availability concerns. MobileGPT~\cite{lee2024mobilegpt} replays memorized executions and AutoDroid-V2~\cite{wen2025autodroid} generates scripts on the device from app documents built offline, reducing this dependence, but both still need the large model for unfamiliar tasks or apps. On-device agents instead specialize small VLMs of 2--4B parameters for GUI grounding and navigation, training them on large-scale GUI data~\cite{YuQi25, wu2025atlas, ZhLi26} or with reinforcement fine-tuning~\cite{luo2025gui, YuLi25}. These strategies improve accuracy, but the models still prefill many visual tokens and decode actions token by token. \sys therefore restructures the inference pipeline itself to cut per-step latency.

\subtopic{Visual Token Reduction.}
Prefill cost can be lowered by trimming the visual tokens that dominate its input. Beyond generic pruning for natural images~\cite{bolya2023token, chen2024image, zhang2024sparsevlm}, GUI-specific methods exploit the structure of UI screens. ShowUI~\cite{lin2025showui} groups adjacent patches of similar color and samples tokens from each group, GUIPruner~\cite{xu2026spatio} keeps edge-rich foregrounds and attention-selected anchors, and AQuaUI~\cite{li2026aquaui} recursively splits a screenshot into regions, finer where visual detail is dense, keeping one token per region. None of them, however, knows which pixels belong to which UI element. \sys instead obtains this knowledge cheaply from the accessibility tree, grouping adjacent patches by UI element and selecting representatives within each group.

\subtopic{Decoding Cost Reduction.} 
Decoding can be avoided by deciding the action in a single pass. GUI-Actor~\cite{NEURIPS2025_16130af9} marks where to tap with a dedicated token instead of generated coordinates, but still decodes the rest of the output. V-Droid~\cite{dai2026v} scores candidate actions in batches with prefill-only verification, but decodes its history updates and text arguments in the cloud, and its cost grows with the number of candidates. Closest to \sys, LiMAC~\cite{christianos2025lightweight} predicts the action type and target with a separate action transformer over UI-tree elements and invokes a VLM only for text. \sys instead predicts every action within the VLM's own prefill pass, retaining its pretrained multimodal capabilities while removing action decoding. The same prefill also supplies the KV cache for on-demand text generation, avoiding a separate VLM pass over the screen and prompt. Moreover, none of the three reports latency measured on a phone. We therefore deploy V-Droid ourselves, but exclude GUI-Actor, which requires a separate planner for task execution, and LiMAC, whose checkpoints are not publicly available.

%% file: 08_Conclusion.tex
\section{Conclusion}
We presented \sys, a fully on-device mobile GUI agent that restructures VLM inference to cut per-step latency without accuracy loss. \sys removes redundant visual tokens using the accessibility tree, predicts actions directly from a single prefill pass while decoding only text arguments, and carries history as a few dozen learned tokens per step. On a Galaxy S26 Ultra, averaged across three benchmarks, it takes 2.05\,s of inference per step and improves the task success rate by 10.7 percentage points over the most accurate baseline; it also completes everyday tasks up to 3.46$\times$ faster. Vision encoding now accounts for most of the remaining latency; we leave reducing it to future work.

%% file: 09_Appendix.tex
\section{Tasks for On-Device Experiments}
\label{app:tasks}

Table~\ref{tab:tasks} lists the ten MAB tasks used in our end-to-end latency and runtime overhead experiments.

\begin{table}[H]
    \centering
    \footnotesize
    \setlength{\tabcolsep}{4pt}
    \caption{The ten MAB tasks used in the on-device experiments.}
    \label{tab:tasks}
    \begin{tabular}{lp{0.68\linewidth}}
        \toprule
        App & Instruction \\
        \midrule
        \multicolumn{2}{l}{\textit{Easy (2 steps)}} \\
        Calendar & Search event `laundry' \\
        Contacts & Search contact Yuzai \\
        File Manager & Search a file named `testfile.txt' \\
        SMS Messenger & Search for the contact `123456789' at top search bar \\
        Music Player & Search playlist `Test' \\
        \midrule
        \multicolumn{2}{l}{\textit{Medium \& Hard (3--9 steps)}} \\
        Calculator & Calculate the result of `12 $\div$ 3' \\
        Calendar & Show events in simple event list, delete the laundry and meeting events. \\
        Calendar & Go to settings and make weeks start on Monday \\
        Gallery & Change the view type to list view \\
        SMS Messenger & Start a conversation with number `123456789', and send a message `i luv u' \\
        \bottomrule
    \end{tabular}
\end{table}

\section{Model and Training Details}
\label{app:modules}

Table~\ref{tab:modules} lists the modules that \sys adds to the backbone. The classifier $M_{\mathrm{loc}}$ takes a 1,416-dimensional input formed by concatenating 128-dimensional projections of $\tilde{h}_{\mathrm{act}}$ and of the hidden states of the selected patch and its eight neighbors, a 128-dimensional sinusoidal encoding of the selected patch's position, and an 8-dimensional binary mask indicating which neighbors are present. Of the two training phases (\secref{sec:impl}), the first, single-step prediction without history, runs for one epoch with a learning rate of $2 \times 10^{-5}$, and the second, training on whole trajectories, runs for two epochs with a learning rate of $1 \times 10^{-5}$. In both phases, the aLoRA adapter uses a separate learning rate of $1 \times 10^{-4}$.

\begin{table}[H]
    \centering
    \footnotesize
    \setlength{\tabcolsep}{4pt}
    \caption{Modules that \sys adds to the Qwen2.5-VL-3B backbone. $a \to b \to c$ denotes an MLP with input, hidden, and output dimensions $a$, $b$, and $c$.}
    \label{tab:modules}
    \begin{adjustbox}{max width=\linewidth}
    \begin{tabular}{llr}
        \toprule
        Module & Dimensions & Params \\
        \midrule
        Location and action tokens & 2$\times$2,048 & 4,096 \\
        Action gate ($M_{\mathrm{gate}}$) & 2,048$\to$128$\to$1 & 262,401 \\
        Location-free classifier ($M_{\mathrm{free}}$) & 2,048$\to$128$\to$6 & 263,046 \\
        Target selection ($M_{\mathrm{query}}$, $M_{\mathrm{key}}$) & 2$\times$(2,048$\to$4,096$\to$2,048) & 33,566,720 \\
         & + attention score$^{\dagger}$ & \\
        Location-based classifier ($M_{\mathrm{loc}}$) & 1,416$\to$128$\to$5$^{\ddagger}$ & 723,077 \\
           aLoRA adapter & rank 32, alpha 32$^{\P}$ & 59,867,136 \\
        \midrule
        History tokens & 30$\times$2,048 & 61,440 \\
        History head & attention$^{\S}$ + scalar $\gamma$ & 16,785,409 \\
        History read & 2$\times$attention$^{\S}$ & 33,570,816 \\
        History adapter & 2,048$\to$2,048$\to$2,048 & 8,396,800 \\
         & + LayerNorm & \\
        \midrule
        Total & & 153,500,941 \\
        \bottomrule
    \end{tabular}
    \end{adjustbox}
    \\[2pt]
    \parbox{\linewidth}{\footnotesize $^{\dagger}$Averaged over 8 heads of dimension 256. $^{\ddagger}$Includes the projections of its inputs to 128 dimensions. $^{\S}$Multi-head attention with four 2,048$\to$2,048 projections and 8 heads of dimension 256. $^{\P}$Applied to all attention and MLP projections of the language model.}
\end{table}

\section{Context Length Analysis}
\label{app:context}
We set the context length to 4,096 tokens (\secref{sec:impl}) to accommodate long tasks. As in typical agents, each step runs a separate inference, whose context contains the current input, the accumulated compact history, and any generated text. We assess the required context length for 540$\times$1200 screenshots under a pessimistic scenario: no token reduction, the longest task instruction in our benchmarks, and the longest text argument typed at every step. In this scenario, the first step requires up to 1,372 tokens, including its output. Each past step contributes only 85 tokens of compact history (\secref{sec:compact_history}), so step $n$ requires at most $1{,}372 + 85(n-1)$ tokens, allowing up to 33 steps within the 4,096-token context. This comes within one step of MAB's largest task-specific limit of 34. In practice, however, token reduction and typical text arguments make the context considerably shorter: in our benchmark experiments at this resolution, the context never exceeded 2,363 tokens.

\section{Number of History Tokens}
\label{app:history}
\begin{figure}[H]               
    \centering
    \includegraphics[width=0.97\linewidth]{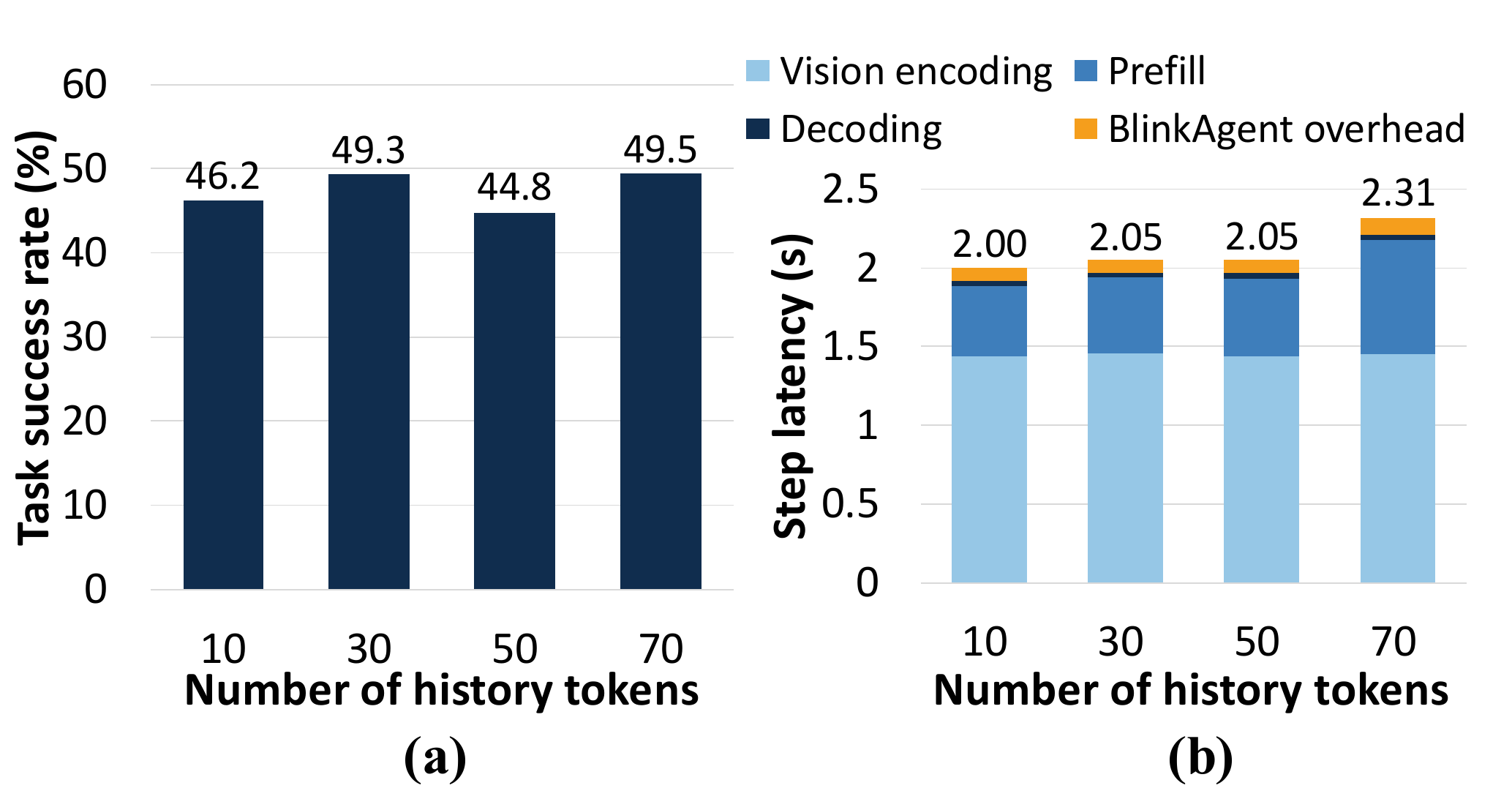}
    \caption{Effect of the number of history tokens.}
    \label{fig:app_history}
\end{figure}

\sys condenses each step into 30 history tokens (\secref{sec:compact_history}). To examine this choice, we compare it with variants trained with 10, 50, and 70 history tokens per step. Figure~\ref{fig:app_history} shows their task success rate and per-step latency, averaged over the three benchmarks. With 10 tokens, the success rate drops by 3.1 percentage points, suggesting that they are too few to summarize a screen. More tokens do not help: with 50, the success rate is 4.5 points lower, and with 70, it is on par, but each step takes 0.26\,s longer, because the history of every past step grows. We therefore use 30 history tokens per step.

%% file: references.bib
@inproceedings{ZhLi26,
 author = {Liu, Zhaoyang and Xie, JingJing and Ding, Zichen and Li, Zehao and Yang, Bowen and Wu, Zhenyu and Wang, Xuehui and Sun, Qiushi and Liu, Shi and others},
 booktitle = {International Conference on Learning Representations},
 title = {ScaleCUA: Scaling Open-Source Computer Use Agents with Cross-Platform Data},
 year = {2026}
}

@inproceedings{nachin2026executorch,
  title={ExecuTorch-A Unified PyTorch Solution to Run ML Models On-Device},
  author={Nachin, Mergen and Desai, Digant and Jia, Stephen and Lai, Chen and Liu, Mengwei and Szwejbka, Jacob and Alvarez, Raziel and Ascani, RJ and Bort, Dave and Candales, Manuel and others},
  booktitle={Proceedings of Machine Learning and Systems},
  year={2026}
}

@inproceedings{ChZh25,
  title={Appagent: Multimodal agents as smartphone users},
  author={Zhang, Chi and Yang, Zhao and Liu, Jiaxuan and Li, Yanda and Han, Yucheng and Chen, Xin and Huang, Zebiao and Fu, Bin and Yu, Gang},
  booktitle={Proceedings of the 2025 CHI conference on human factors in computing systems},
  year={2025}
}

@inproceedings{JuWa24,
 author = {Wang, Junyang and Xu, Haiyang and Jia, Haitao and Zhang, Xi and Yan, Ming and Shen, Weizhou and Zhang, Ji and Huang, Fei and Sang, Jitao},
 booktitle = {Advances in Neural Information Processing Systems},
 title = {Mobile-Agent-v2: Mobile Device Operation Assistant with Effective Navigation via Multi-Agent Collaboration},
 year = {2024}
}

@inproceedings{wen2024autodroid,
  title={Autodroid: Llm-powered task automation in android},
  author={Wen, Hao and Li, Yuanchun and Liu, Guohong and Zhao, Shanhui and Yu, Tao and Li, Toby Jia-Jun and Jiang, Shiqi and Liu, Yunhao and Zhang, Yaqin and Liu, Yunxin},
  booktitle={Proceedings of the 30th annual international conference on Mobile computing and networking},
  year={2024}
}

@inproceedings{lee2024mobilegpt,
  title={Mobilegpt: Augmenting llm with human-like app memory for mobile task automation},
  author={Lee, Sunjae and Choi, Junyoung and Lee, Jungjae and Wasi, Munim Hasan and Choi, Hojun and Ko, Steve and Oh, Sangeun and Shin, Insik},
  booktitle={Proceedings of the 30th Annual International Conference on Mobile Computing and Networking},
  year={2024}
}

@inproceedings{dai2026v,
  title={V-Droid: Advancing Mobile GUI Agent Through Generative Verifiers},
  author={Dai, Gaole and Jiang, Shiqi and Cao, Ting and Li, Yuanchun and Yang, Yuqing and Tan, Rui and Li, Mo and Qiu, Lili},
  booktitle={Proceedings of the 32nd Annual International Conference on Mobile Computing and Networking},
  year={2026}
}

@inproceedings{christianos2025lightweight,
  title={Lightweight neural app control},
  author={Christianos, Filippos and Papoudakis, Georgios and Coste, Thomas and Hao, Jianye and Wang, Jun and Shao, Kun},
  booktitle={International Conference on Learning Representations},
  year={2025}
}

@inproceedings{gim2024prompt,
  title={Prompt cache: Modular attention reuse for low-latency inference},
  author={Gim, In and Chen, Guojun and Lee, Seung-seob and Sarda, Nikhil and Khandelwal, Anurag and Zhong, Lin},
  journal={Proceedings of Machine Learning and Systems},
  year={2024}
}

@inproceedings{ICLR2025_01a83bc2,
 author = {Rawles, Chris and Clinckemaillie, Sarah and Chang, Yifan and Waltz, Jonathan and Lau, Gabrielle and Fair, Marybeth and Li, Alice and Bishop, William and Li, Wei and Campbell-Ajala, Folawiyo and Toyama, Daniel and Berry, Robert and Tyamagundlu, Divya and Lillicrap, Timothy and Riva, Oriana},
 booktitle = {International Conference on Learning Representations},
 title = {AndroidWorld: A Dynamic Benchmarking Environment for Autonomous Agents},
 year = {2025}
}

@inproceedings{xu2025fast,
  title={Fast on-device llm inference with npus},
  author={Xu, Daliang and Zhang, Hao and Yang, Liming and Liu, Ruiqi and Huang, Gang and Xu, Mengwei and Liu, Xuanzhe},
  booktitle={Proceedings of the 30th ACM International Conference on Architectural Support for Programming Languages and Operating Systems},
  year={2025}
}

@inproceedings{xu2025androidlab,
  title={Androidlab: Training and systematic benchmarking of android autonomous agents},
  author={Xu, Yifan and Liu, Xiao and Sun, Xueqiao and Cheng, Siyi and Yu, Hao and Lai, Hanyu and Zhang, Shudan and Zhang, Dan and Tang, Jie and Dong, Yuxiao},
  booktitle={Proceedings of the 63rd Annual Meeting of the Association for Computational Linguistics},
  year={2025}
}

@inproceedings{li2024effects,
  title={On the effects of data scale on ui control agents},
  author={Li, Wei and Bishop, William and Li, Alice and Rawles, Chris and Campbell-Ajala, Folawiyo and Tyamagundlu, Divya and Riva, Oriana},
  booktitle={Advances in Neural Information Processing Systems},
  year={2024}
}

@inproceedings{tian2026agentprog,
  title={Agentprog: Empowering long-horizon gui agents with program-guided context management},
  author={Tian, Shizuo and Wen, Hao and Chen, Yuxuan and Liu, Jiacheng and Zhao, Shanhui and Liu, Guohong and Ren, Ju and Liu, Yunxin and Li, Yuanchun},
  booktitle={Proceedings of the 24th Annual International Conference on Mobile Systems, Applications and Services},
  year={2026}
}

@inproceedings{wen2025autodroid,
  title={Autodroid-v2: Boosting slm-based gui agents via code generation},
  author={Wen, Hao and Tian, Shizuo and Pavlov, Borislav and Du, Wenjie and Li, Yixuan and Chang, Ge and Zhao, Shanhui and Liu, Jiacheng and Liu, Yunxin and Zhang, Ya-Qin and others},
  booktitle={Proceedings of the 23rd Annual International Conference on Mobile Systems, Applications and Services},
  year={2025}
}

@inproceedings{wu2025atlas,
  title={OS-ATLAS: Foundation action model for generalist GUI agents},
  author={Wu, Zhiyong and Wu, Zhenyu and Xu, Fangzhi and Wang, Yian and Sun, Qiushi and Jia, Chengyou and Cheng, Kanzhi and Ding, Zichen and Chen, Liheng and Liang, Paul Pu and others},
  booktitle={International Conference on Learning Representations},
  year={2025}
}

@inproceedings{bolya2023token,
title={Token Merging: Your ViT But Faster},
author={Daniel Bolya and Cheng-Yang Fu and Xiaoliang Dai and Peizhao Zhang and Christoph Feichtenhofer and Judy Hoffman},
booktitle={The Eleventh International Conference on Learning Representations },
year={2023},
}

@inproceedings{lu2025bluelm,
  title={Bluelm-v-3b: Algorithm and system co-design for multimodal large language models on mobile devices},
  author={Lu, Xudong and Chen, Yinghao and Chen, Cheng and Tan, Hui and Chen, Boheng and Xie, Yina and Hu, Rui and Tan, Guanxin and Wu, Renshou and Hu, Yan and others},
  booktitle={2025 IEEE/CVF Conference on Computer Vision and Pattern Recognition (CVPR)},
  year={2025},
}

@inproceedings{khayatkhoei2025mllms,
  title={Mllms know where to look: Training-free perception of small visual details with multimodal llms},
  author={Khayatkhoei, Mahyar and Chhikara, Prateek and Ilievski, Filip and others},
  booktitle={International Conference on Learning Representations},
  year={2025}
}

@inproceedings{kang2025your,
  title={Your large vision-language model only needs a few attention heads for visual grounding},
  author={Kang, Seil and Kim, Jinyeong and Kim, Junhyeok and Hwang, Seong Jae},
  booktitle={2025 IEEE/CVF Conference on Computer Vision and Pattern Recognition (CVPR)},
  year={2025},
}

@inproceedings{lu2025genieblue,
  title={GenieBlue: Integrating both Linguistic and Multimodal Capabilities for Large Language Models on Mobile Devices},
  author={Lu, Xudong and Chen, Yinghao and Wu, Renshou and Gao, Haohao and Chen, Xi and Yang, Xue and Zhao, Xiangyu and Zhou, Aojun and Li, Fangyuan and Wen, Yafei and others},
  booktitle={2025 IEEE/CVF International Conference on Computer Vision (ICCV)},
  year={2025},
}

@inproceedings{lin2025showui,
  title={Showui: One vision-language-action model for gui visual agent},
  author={Lin, Kevin Qinghong and Li, Linjie and Gao, Difei and Yang, Zhengyuan and Wu, Shiwei and Bai, Zechen and Lei, Stan Weixian and Wang, Lijuan and Shou, Mike Zheng},
  booktitle={2025 IEEE/CVF Conference on Computer Vision and Pattern Recognition (CVPR)},
  year={2025},
}

@inproceedings{chen2024image,
  title={An image is worth 1/2 tokens after layer 2: Plug-and-play inference acceleration for large vision-language models},
  author={Chen, Liang and Zhao, Haozhe and Liu, Tianyu and Bai, Shuai and Lin, Junyang and Zhou, Chang and Chang, Baobao},
  booktitle={European Conference on Computer Vision},
  year={2024},
}

@inproceedings{NEURIPS2025_16130af9,
 author = {Wu, Qianhui and Cheng, Kanzhi and Yang, Rui and Zhang, Chaoyun and Yang, Jianwei and others},
 booktitle = {Advances in Neural Information Processing Systems},
 title = {GUI-Actor: Coordinate-Free Visual Grounding for GUI Agents},
 year = {2025}
}

@inproceedings{vasu2025fastvlm,
  title={Fastvlm: Efficient vision encoding for vision language models},
  author={Vasu, Pavan Kumar Anasosalu and Faghri, Fartash and Li, Chun-Liang and Koc, Cem and True, Nate and Antony, Albert and Santhanam, Gokula and Gabriel, James and Grasch, Peter and Tuzel, Oncel and others},
  booktitle={Proceedings of the IEEE/CVF Conference on Computer Vision and Pattern Recognition},
  year={2025}
}

@inproceedings{NEURIPS2025_4d0b6303,
 author = {Greenewald, Kristjan and Lastras, Luis and Parnell, Thomas and Shah, Vraj and Popa, Lucian and Zizzo, Giulio and Gunasekara, Chulaka and Rawat, Ambrish and Cox, David},
 booktitle = {Advances in Neural Information Processing Systems},
 title = {Activated LoRA: Fine-tuned LLMs for Intrinsics},
 year = {2025}
}

@inproceedings{zhang2024android,
  title={Android in the zoo: Chain-of-action-thought for gui agents},
  author={Zhang, Jiwen and Wu, Jihao and Yihua, Teng and Liao, Minghui and Xu, Nuo and Xiao, Xiao and Wei, Zhongyu and Tang, Duyu},
  booktitle={Findings of the Association for Computational Linguistics: EMNLP 2024},
  year={2024}
}

@inproceedings{chai2025amex,
  title={Amex: Android multi-annotation expo dataset for mobile gui agents},
  author={Chai, Yuxiang and Huang, Siyuan and Niu, Yazhe and Xiao, Han and Liu, Liang and Wang, Guozhi and Zhang, Dingyu and Ren, Shuai and Li, Hongsheng},
  booktitle={Findings of the Association for Computational Linguistics: ACL 2025},
  year={2025}
}

@inproceedings{vu2023voicify,
  title={Voicify your ui: Towards android app control with voice commands},
  author={Vu, Minh Duc and Wang, Han and Li, Zhuang and Haffari, Gholamreza and Xing, Zhenchang and Chen, Chunyang},
  booktitle={Proceedings of the ACM on Interactive, Mobile, Wearable and Ubiquitous Technologies},
  year={2023},
}

@article{owen1998strategic,
  title={Strategic facility location: A review},
  author={Owen, Susan Hesse and Daskin, Mark S},
  journal={European journal of operational research},
  volume={111},
  number={3},
  year={1998},
  publisher={Elsevier}
}

@preprint{wang2024mobile,
  title={Mobile-agent: Autonomous multi-modal mobile device agent with visual perception},
  author={Wang, Junyang and Xu, Haiyang and Ye, Jiabo and Yan, Ming and Shen, Weizhou and Zhang, Ji and Huang, Fei and Sang, Jitao},
  eprint={2401.16158},
  archivePrefix={arXiv},
  year={2024}
}

@preprint{chen2025heterollm,
  title={HeteroLLM: Accelerating Large Language Model Inference on Mobile SoCs with Heterogeneous AI Accelerators},
  author={Chen, Le and Feng, Dahu and Feng, Erhu and Wang, Yingrui and Zhao, Rong and Xia, Yubin and Chen, Haibo and Xu, Pinjie},
  year={2025},
  eprint={2501.14794},
  archivePrefix={arXiv},
}

@preprint{zhang2024sparsevlm,
  title={Sparsevlm: Visual token sparsification for efficient vision-language model inference},
  author={Zhang, Yuan and Fan, Chun-Kai and Ma, Junpeng and Zheng, Wenzhao and Huang, Tao and Cheng, Kuan and Gudovskiy, Denis and Okuno, Tomoyuki and Nakata, Yohei and Keutzer, Kurt and others},
  eprint={2410.04417},
  archivePrefix={arXiv},
  year={2024}
}

@preprint{xu2026spatio,
  title={Spatio-Temporal Token Pruning for Efficient High-Resolution GUI Agents},
  author={Xu, Zhou and Zhou, Bowen and Wang, Qi and Feng, Shuwen and Xiao, Jingyu},
  eprint={2602.23235},
  archivePrefix={arXiv},
  year={2026}
}

@preprint{cheng2026openmobile,
  title={OpenMobile: Building open mobile agents with task and trajectory synthesis},
  author={Cheng, Kanzhi and Li, Zehao and Ma, Zheng and Chen, Nuo and Cao, Jialin and Sun, Qiushi and Ding, Zichen and Xu, Fangzhi and Yan, Hang and Chen, Jiajun and others},
  eprint={2604.15093},
  archivePrefix={arXiv},
  year={2026}
}

@preprint{luo2025gui,
  title={Gui-r1: A generalist r1-style vision-language action model for gui agents},
  author={Luo, Run and Wang, Lu and He, Wanwei and Chen, Longze and Li, Jiaming and Xia, Xiaobo},
  eprint={2504.10458},
  archivePrefix={arXiv},
  year={2025}
}

@preprint{li2026aquaui,
  title={AQuaUI: Visual Token Reduction for GUI Agents with Adaptive Quadtrees},
  author={Li, Yuankai and Zhu, Tinghui and Son, Ha Min and Zhao, Zhe and Liu, Xin and Chen, Muhao},
  eprint={2605.19260},
  archivePrefix={arXiv},
  year={2026}
}

@preprint{wang2025mobile,
  title={Mobile-agent-e: Self-evolving mobile assistant for complex tasks},
  author={Wang, Zhenhailong and Xu, Haiyang and Wang, Junyang and Zhang, Xi and Yan, Ming and Zhang, Ji and Huang, Fei and Ji, Heng},
  eprint={2501.11733},
  archivePrefix={arXiv},
  year={2025}
}

@preprint{ansah2026insight,
  title={Insight: Enhancing Mobile Accessibility for Blind and Visually Impaired Users with LLMs},
  author={Ansah, Joshua Owusu and Kapoor, Anuj and Khanna, Ayush and Vinod, Manvika and Njeck, Precious and Gao, Shuai},
  eprint={2605.09803},
  archivePrefix={arXiv},
  year={2026}
}

@preprint{wang2024mobileagentbench,
  title={Mobileagentbench: An efficient and user-friendly benchmark for mobile llm agents},
  author={Wang, Luyuan and Deng, Yongyu and Zha, Yiwei and Mao, Guodong and Wang, Qinmin and Min, Tianchen and Chen, Wei and Chen, Shoufa},
  eprint={2406.08184},
  archivePrefix={arXiv},
  year={2024}
}

@preprint{ShBa25,
  title         = {{Qwen2.5-VL} Technical Report},
  author        = {Shuai Bai and Keqin Chen and Xuejing Liu
                   and Jialin Wang and Wenbin Ge and Sibo Song
                   and Kai Dang and others},
  year          = {2025},
  archivePrefix = {arXiv},
  eprint        = {2502.13923},
}

@preprint{YuQi25,
      title={UI-TARS: Pioneering Automated GUI Interaction with Native Agents}, 
      author={Yujia Qin and Yining Ye and Junjie Fang and Haoming Wang and Shihao Liang and Shizuo Tian and Junda Zhang and Jiahao Li and Yunxin Li and others},
      year={2025},
      eprint={2501.12326},
      archivePrefix={arXiv},
}

@preprint{YuLi25,
      title={InfiGUI-R1: Advancing Multimodal GUI Agents from Reactive Actors to Deliberative Reasoners}, 
      author={Yuhang Liu and Pengxiang Li and Congkai Xie and Xavier Hu and Xiaotian Han and Shengyu Zhang and Hongxia Yang and Fei Wu},
      year={2025},
      eprint={2504.14239},
      archivePrefix={arXiv},
}

@preprint{ChSh25,
      title={Large Language Model-Brained GUI Agents: A Survey}, 
      author={Chaoyun Zhang and Shilin He and Jiaxu Qian and Bowen Li and Liqun Li and Si Qin and Yu Kang and Minghua Ma and Guyue Liu and Qingwei Lin and Saravan Rajmohan and Dongmei Zhang and Qi Zhang},
      year={2025},
      eprint={2411.18279},
      archivePrefix={arXiv},
}

@preprint{yang2025qwen3,
  title={Qwen3 technical report},
  author={Yang, An and Li, Anfeng and Yang, Baosong and Zhang, Beichen and Hui, Binyuan and Zheng, Bo and Yu, Bowen and Gao, Chang and Huang, Chengen and Lv, Chenxu and others},
  eprint={2505.09388},
  archivePrefix={arXiv},
  year={2025}
}

@preprint{sun2025digidata,
  title={DigiData: Training and Evaluating General-Purpose Mobile Control Agents},
  author={Sun, Yuxuan and Wang, Manchen and Qian, Shengyi and Wong, William R and Gan, Eric and D'Oro, Pierluca and others},
  eprint={2511.07413},
  archivePrefix={arXiv},
  year={2025}
}

@misc{ShWa25,
      title={GUI Agents with Foundation Models: A Comprehensive Survey}, 
      author={Shuai Wang and Weiwen Liu and Jingxuan Chen and Yuqi Zhou and Weinan Gan and Xingshan Zeng and Yuhan Che and Shuai Yu and Xinlong Hao and Kun Shao and Bin Wang and Chuhan Wu and Yasheng Wang and Ruiming Tang and Jianye Hao},
      year={2025},
      eprint={2411.04890},
      archivePrefix={arXiv},
}

@misc{google2026androidagents,
  author       = {Matthew McCullough},
  title        = {The Intelligent {OS}: Making {AI} Agents More Helpful for {Android} Apps},
  year         = {2026},
  howpublished = {Android Developers Blog},
  url          = {https://android-developers.googleblog.com/2026/02/the-intelligent-os-making-ai-agents.html},
}

@misc{samsung2026agenticai,
  author       = {{Samsung Electronics}},
  title        = {{Samsung Unpacked} February 2026: Full Replay and Highlights},
  year         = {2026},
  howpublished = {Samsung Business Insights},
  url          = {https://insights.samsung.com/2026/02/25/samsung-unpacked-february-2026-full-replay-and-highlights/},
}

@misc{honor2024magic7,
  author       = {{HONOR}},
  title        = {{HONOR} Introduces the {AI}-powered {HONOR Magic7} Series in China},
  year         = {2024},
  howpublished = {HONOR Global},
  url          = {https://www.honor.com/global/news/honor-magic7-china-launch/},
}

@misc{apple2026siriai,
  author       = {{Apple Inc.}},
  title        = {Apple Introduces {Siri AI}, a Profoundly More Capable and Personal Assistant},
  howpublished = {Apple Newsroom}, 
  url = {https://www.apple.com/newsroom/2026/06/apple-introduces-siri-ai-a-profoundly-more-capable-and-personal-assistant/},
  year         = {2026},
}

@misc{qairt,
  author       = {{Qualcomm Technologies, Inc.}},
  title        = {Qualcomm AI Runtime SDK ({QAIRT})},
  howpublished = {\url{https://www.qualcomm.com/developer/software/qualcomm-ai-runtime-sdk-qairt}},
  year         = {2026},
}

@misc{perfetto,
  author       = {{Google}},
  title        = {Perfetto: System profiling, app tracing and trace analysis},
  howpublished = {\url{https://perfetto.dev/}},
  note         = {Accessed: 2026-11-30}
}

@misc{androidthermal,
  author       = {{Android Open Source Project}},
  title        = {Thermal mitigation},
  howpublished = {\url{https://source.android.com/docs/core/power/thermal-mitigation}},
  note         = {Accessed: 2026-11-30}
}
